%% file: main.tex
\documentclass[10pt,twocolumn,letterpaper]{article}

\usepackage[pagenumbers]{paperstyle}

\input{preamble}

\definecolor{linkblue}{rgb}{0.21,0.49,0.74}
\usepackage[pagebackref,breaklinks,colorlinks,allcolors=linkblue]{hyperref}

\usepackage{placeins}

\title{Gentection: Generative Priors for Label-Free Multi-Sensor Detection}

\author{Alon Levy$^{1,2}$ \qquad Dov Danon$^{2}$ \qquad Lior Wayn$^{3}$\\
Nathaniel Shimoni$^{4}$ \qquad Rimon Shy Molakandov$^{5}$ \qquad Amit H. Bermano$^{2}$\\[0.9em]
\normalsize $^{1}$Hebrew University of Jerusalem \qquad $^{2}$Tel Aviv University \qquad $^{3}$Independent Researcher\\
\normalsize $^{4}$Ben Gurion University of the Negev \qquad $^{5}$MICA medical AI}

\begin{document}
\maketitle
\setlength{\stripsep}{2pt plus 2pt minus 2pt}
\input{fig/teaser}
\input{sec/0_abstract}
\input{sec/1_intro}
\input{sec/2_related}

\input{sec/3_method}

\input{sec/4_experiments}

\input{sec/5_conclusion}

\section*{LLM Usage Statement}
In our work, we used Claude (Anthropic) to phrase and edit text, search for, understand and cite related work, write code, help design and run experiments and analyze their results, produce figures and tables, and prepare our datasets, with no data generated by an LLM. In each case we reviewed, edited or approved the tool's output. We did not use it for research ideas, hypotheses, claims or conclusions. Every number in the paper was verified against our experiment results, and every description of prior work against the cited paper. We take responsibility for the final content of this work, including text, claims and artifacts produced with the aid of generative AI.
\FloatBarrier
{
    \small
    \bibliographystyle{ieeenat_fullname}
    \bibliography{main}
}

\clearpage
\setcounter{section}{0}
\setcounter{table}{0}
\setcounter{figure}{0}
\setcounter{equation}{0}
\renewcommand{\thetable}{S\arabic{table}}
\renewcommand{\thefigure}{S\arabic{figure}}
\renewcommand{\theequation}{S\arabic{equation}}
\renewcommand{\thesection}{\Alph{section}}
\renewcommand{\theHsection}{S\arabic{section}}
\renewcommand{\theHtable}{S\arabic{table}}
\renewcommand{\theHfigure}{S\arabic{figure}}
\renewcommand{\theHequation}{S\arabic{equation}}
\renewcommand{\numberline}[1]{#1\hspace{1em}}
\let\mainpapercontentsline\contentsline
\renewcommand{\contentsline}[4]{}
\makeatletter
\immediate\write\@auxout{\string\@writefile{toc}{\string\let\string\contentsline\string\mainpapercontentsline}}
\makeatother
\newpage
\twocolumn[
\centering
\Large
\textbf{Supplementary Material}\\
\vspace{1.0em}
]

\input{sec/X_suppl}

\clearpage\clearpage
\end{document}

%% file: preamble.tex
\usepackage{cuted}

\usepackage{caption}

\usepackage{booktabs}
\usepackage{colortbl}

%% file: fig/teaser.tex
\begin{strip}
\centering
\includegraphics[width=0.95\linewidth]{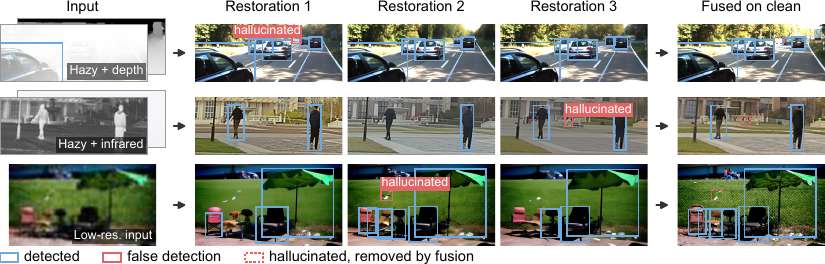}
\captionsetup{hypcap=false}
\captionof{figure}{\textit{\textbf{Gentection}} restores degraded RGB input images with optional additional modalities (left) in order to improve detection of an unaltered detector. Using a lightly adapted generator, the restoration is performed a few times (middle). The detection results of each restoration are fused together, and are drawn on the original undegraded image (right). The fusion keeps objects the restorations agree on and drops hallucinations (dashed).
}%
\captionsetup{hypcap=true}
\label{fig:teaser}%
\vspace{13pt}
\end{strip}

%% file: sec/0_abstract.tex
\begin{abstract}
Degraded images are a pain point for many practical detection scenarios. Typical approaches require training a detector or a restorer for each degradation, with dedicated losses, and large amounts of labeled data. The extensive knowledge of generative priors can be employed to circumvent training, but current literature using generative models strays away from the prior through training and hallucination-reducing restrictions. We present \textbf{\textit{Gentection}}, a generative framework for improved detection under degradation with little training and no labels. A lightweight adapter trained on a small set of clean and synthetically degraded pairs suffices to restore various degradations, and naturally supports additional modalities through conditioning. \textbf{\textit{Gentection}} further leverages the model's noise as a signal for confidence: we restore each image several times, and objects the restorations agree on are far more likely to be real. This raises accuracy and suppresses hallucination. Experiments across synthetic haze with an infrared or depth reference, super-resolution and real haze show that \textbf{\textit{Gentection}} outperforms state-of-the-art restoration and fusion methods trained on the same data even when including labels. In the medical domain, \textbf{\textit{Gentection}} is demonstrated to bridge the gap between non-invasive and accurate imaging in breast lesion detection.\\
Our code and trained adapters are available at: \url{https://gentection.github.io}
\end{abstract}

%% file: sec/1_intro.tex
\section{Introduction}
\label{sec:intro}

Object detection is a core component of countless applications (e.g. driving, robotics, security) where images are often degraded. Fog, smoke or even communication streaming errors reduce resolution, contrast or overall fine details that detection often relies on. To improve robustness to degradation, the straightforward approach trains or fine-tunes a detector with the corruption in the data~\cite{huang2020dsnet,liu2022iayolo,sakaridis2018foggy}, optionally reinforced with other modalities such as thermal~\cite{shen2024icafusion} or depth~\cite{bijelic2020seeing}. However, training a detector requires labeled data that is expensive to collect, and using multiple modalities raises questions about their fusion, typically answered anew for each detector and sensor pair~\cite{guo2024damsdet,palladin2024samfusion,zhang2024e2emfd}.

Recent work complements, or sometimes replaces, this approach by using image generation~\cite{li2024lightdiff}. Generators are trained on far more data and with larger architectures than detectors, and by restoring the degraded input before detection~\cite{kim2025edtr}, their extensive knowledge can be leveraged. These methods, however, do not take full advantage of the prior. They usually fuse the domains into a hybrid image~\cite{liu2022m3fd} that neither a pretrained generator nor a clean-trained detector has seen, requiring training and labeled data. In addition, existing generative restorers constrain or suppress the generator's randomness~\cite{kim2025edtr} to reduce hallucinations, restricting the prior's generative capabilities in the process.

Instead, we leverage the generative prior directly and treat its randomness as information rather than as a defect. We present \textbf{\textit{Gentection}}, a generative framework that improves detection under degradation with little training and no labels (\cref{fig:overview}). A frozen flow-matching generator~\cite{flux2} is adapted with a Low-Rank Adapter (LoRA)~\cite{hu2022lora} trained only on pairs of clean and synthetically degraded images (\cref{sec:method_restorer}). At test time, the model restores the degraded quality of a given frame and passes it to a pretrained unaltered detector. Additional modalities are natively supported, simply by feeding the additional map as a condition (\cref{sec:method_reference}).
To further improve performance, we draw several restorations of the same input with different seeds, run the detector on each one, and fuse the results (\cref{sec:method_detect}).
This reinforces input-anchored restorations vs. arbitrary hallucination, boosting detection at the cost of more computation, with notable gains up to seven samples (\cref{fig:seed_votes}).

We demonstrate that \textit{\textbf{Gentection}} is a simple to use and robust approach across several settings, varying the degradation, the detector, the domain and the additional modality. For synthetic haze, we evaluate RGB, RGB + infrared (IR) and RGB + depth variants on established datasets
(\cref{tab:main_m3fd,tab:main_kitti}).
We further showcase real haze (\cref{tab:main_haze}), low resolution as an additional degradation,
and apply our method for breast lesion detection. In every setting the detector is trained on clean data and left untouched, and the restorer is trained without labels from the degraded domain. Whether measuring mAP$_{50\text{-}95}$ on the recent YOLO26x detector~\cite{jocher2026yolo26}, or the lesion detection rate of a mammography detector, we consistently see drastic improvements compared to vanilla detection, results comparable to or better than supervised approaches that employ expensive labeled training, and superior results when fusing three or more restorations.

By using the generative prior when compute is available, \textit{\textbf{Gentection}} is complementary to techniques that seek to improve the detector itself.

%% file: sec/2_related.tex
\section{Related Work}
\label{sec:related}

\paragraph{Adapting detection to degradation.}
The most common approach to addressing sensor degradation is the supervised one. These methods train the detector directly~\cite{sakaridis2018foggy,liu2022iayolo,huang2020dsnet}, perform domain adaptation~\cite{chen2018dafrcnn,li2022adaptiveteacher} or train task-driven restorers~\cite{kim2024sr4ir,kim2025edtr}. All of these need labeled box data to retrain or fine-tune the various components. This data is expensive and is typically required in large amounts.
Dehazers~\cite{he2011dcp,ma2025coa,qiu2023mbtaylorformer,fu2025ipcdehaze}, super-resolution networks~\cite{liang2021swinir}, all-in-one restorers~\cite{cui2025adair,zheng2024diffuir} and restorers built on a large diffusion prior~\cite{yu2024supir,wu2024osediff,wang2025diffdehaze}, while showing great improvement, each rely on a prior, network, loss or sampler built for their specific task, often with large training sets. In contrast, we demonstrate the same detection quality can be achieved, if not improved, without expensive data collection and training.
An alternative label-free approach links a frozen restorer and a frozen detector with a translator learned for each detector and condition~\cite{wu2024vat}. This still requires detector-specific training, whereas our adapter does not depend on the detector, so one restoration serves any detector.

\paragraph{Additional modalities.}
Similarly to the degradation case, the most straightforward solution to leveraging multiple sensing modalities is the supervised approach. Fusion detectors~\cite{shen2024icafusion,bijelic2020seeing} and modality translators~\cite{medeiros2024modtr} both require boxes for training.
Sharing the same drawback, image fusers~\cite{liu2022m3fd,tgecnet2025,li2026iassf,zhang2026recofuse,drfdiff2026} merge infrared and visible images into one frame that a clean-trained RGB detector has not seen, and the detector is retrained on these frames~\cite{liu2022m3fd,tgecnet2025,zhang2026recofuse}.
Guided dehazers restore the visible image with infrared~\cite{yu2024vifnet} or estimated depth~\cite{wang2024selfpromer}, as do the visible branches of recent fusers~\cite{li2026iassf,zhang2026recofuse}, each with a network designed for that pairing.
Relying on the knowledge of a foundation model, we instead feed the additional maps to the generator as conditions, with no component design, data collection or detector training.

%% file: sec/3_method.tex
\section{Method}
\label{sec:method}

\input{fig/overview}

\paragraph{Overview.}
Instead of adapting the detector, \textbf{\textit{Gentection}} addresses multiple modalities and RGB degradations by restoring the degraded image, so any detector can be employed downstream, and the clean images remain as artifacts to be inspected for explainability or other algorithms.
The method requires a short training phase (\cref{fig:overview}, top). During this phase, a large pretrained generator is adapted with a LoRA on a synthetic dataset, learning to restore the input degraded image, optionally guided by an aligned infrared or depth image given as a second reference~(\cref{sec:method_reference}).
At test time (\cref{fig:overview}, bottom), images are simply restored using our adapted model before they are fed to a detector. To further enhance confidence and improve performance, we draw several restorations of the same input with different noise seeds, run the detector on each, and fuse the results~(\cref{sec:method_detect}).

\subsection{Generation for Detection}
\label{sec:method_restorer}
A large pretrained generative prior has a good notion of what different scenes and objects look like.
This makes it a natural tool for image restoration. Since modern models accept multiple reference images, it is also a versatile one, useful across degradations, datasets, scenes and modalities.

\label{sec:method_reference}%
We build on FLUX.2-dev~\cite{flux2}, a frozen flow-matching transformer that accepts several reference images. We give it the degraded image, and the second modality when available, as reference images, together with a fixed text prompt that spares a captioner. Using the model's own input avoids a control branch such as ControlNet~\cite{zhang2023controlnet}, which would need its own design and training. We then train a LoRA~\cite{hu2022lora} on the attention and MLP projections as the only trainable part, with the flow-matching loss~\cite{lipman2023flow} toward the clean frame alone.

While knowledgeable, a backbone generator does not perform well on the restoration task without adaptation. It tends to leak colors and appearance from the additional modality into the RGB domain, and add creative details to the results.
Adapting with image pairs essentially teaches the model what the degradation does and how to consider the second modality (\cref{sec:exp_ablation}), without distorting the original prior, and with a dataset as small as a few thousand images. We train one adapter per domain and input set (synthetic haze with RGB only, with infrared or with depth, low resolution and medical), so that adapters with and without the second modality are compared on the same training frames (\cref{sec:exp_setup}). The undegraded image can then be readily fed to a downstream detector with no additional changes.

Formally, let $x$ be a degraded image, $m$ an optional aligned second modality and $y$ the clean image. The generator $G_{\theta,p}$, with frozen pretrained weights, LoRA weights $\theta$ and a fixed prompt $p$, takes a noise sample $z$ and the references $x$ and $m$, and returns a restoration $\hat{y} = G_{\theta,p}(z, x, m)$. Only $\theta$ is trained, with the flow-matching loss on pairs of $(x, m)$ and $y$. At test time we draw $z_1, \dots, z_K$, restore $\hat{y}_k = G_{\theta,p}(z_k, x, m)$, run a detector $D$ on each to get box sets $B_k = D(\hat{y}_k)$, and fuse them into $\hat{B} = F(B_1, \dots, B_K)$ (\cref{sec:method_detect}).

\subsection{Multi-seed Detection}
\label{sec:method_detect}
A generative prior restores an image by adding probable details given the context. Those details do not always match the original scene.
Moreover, the generator returns an image with no measure of confidence, and hallucinated objects are drawn as sharply as real ones, posing the risk of false detections.
Generative restorers built for detection usually suppress this randomness, with one or a few denoising steps started from a lightly noised pre-restored image~\cite{kim2025edtr}, strictly limiting generative capabilities.
Other methods use light noise to steer an input image away from an adversarial attack while keeping its content, and then restore it with diffusion several times, using the restorations as a majority vote for a classifier~\cite{xiao2023densepure}.

We instead use the randomness distribution as a proxy for the prior's certainty: each restoration is generated from fresh noise conditioned on the references, rather than from a noised copy of the degraded image. A real object is pinned by evidence in the references, so it tends to recur across samples, whereas a hallucinated one is filled in and depends on the noise, so it tends to appear in some samples and not in others. The persistence of an object across samples thus becomes the prior's confidence in it.

The usual estimates of detection uncertainty sample the detector's own noise by varying the detector or the input, with test-time image-space augmentations, and fusing the boxes with weighted boxes fusion (WBF)~\cite{solovyev2021wbf}. We instead vary the generator, the most capable part of the pipeline: we restore the same input $K$ times with different seeds, run the detector on every restoration $\hat{y}_k$, and fuse the $K$ box sets $B_k$. Overlapping boxes of the same class are aggregated into a cluster. For a cluster $\mathcal{C}$ of boxes $b_i$ with confidence scores $s_i$, the fused box coordinates $\hat{b}$ are averaged, weighted by the scores, and the fused score $\hat{s}$ combines the member scores with the noisy-or method~\cite{pearl1988probabilistic}:
\par\noindent
\begin{minipage}{0.5\linewidth}
\begin{equation}
  \hat{b} = \frac{\sum_{i \in \mathcal{C}} s_i\, b_i}{\sum_{i \in \mathcal{C}} s_i}
\end{equation}
\end{minipage}%
\begin{minipage}{0.5\linewidth}
\begin{equation}
  \hat{s} = 1 - \prod_{i \in \mathcal{C}} (1 - s_i)
\end{equation}
\end{minipage}
\par\vspace{2pt}

The noisy-or reads each detection score as the probability that the object is real. If the restorations were independent, it would be the probability that at least one of the agreeing detections is correct. Every restoration that finds the object raises its score, so real objects, which recur across restorations, rank above hallucinated ones, which tend to appear in a single restoration and keep their low score. If we were to use WBF instead, it would leave a weak but recurring object at its weak score and be less accurate~(\cref{tab:ablation}).
To keep this affordable while keeping most of the gain, we use three restorations of 8 denoising steps each.
In preliminary experiments, using 8 steps did not reduce detection accuracy.

%% file: fig/overview.tex
\begin{figure*}[t]
\centering
\includegraphics[width=\textwidth]{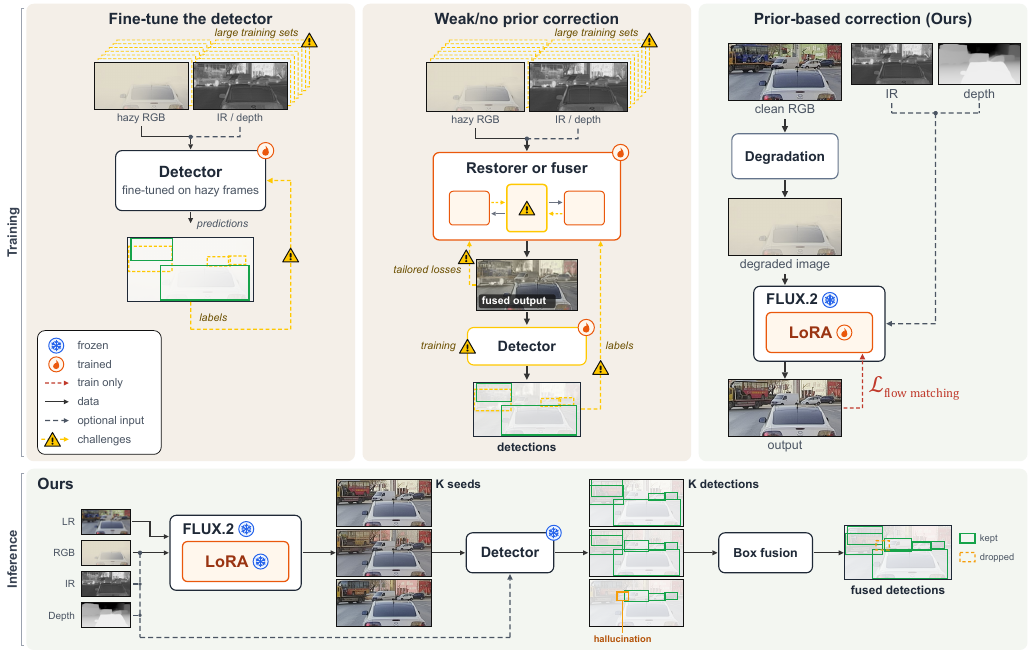}
\caption{\textbf{Method Overview.} During training (top), most methods fine-tune the detector directly (left). This requires bounding box labels and large datasets.
Methods with a weak or no prior (middle) train a restorer or fuser, often with several introduced components, tailored losses, and large labeled training sets. They also typically produce a fused image that requires fitting a detector to the output. Our method alleviates these challenges (yellow) by using the generative prior (right). Clean frames are synthetically degraded, and a LoRA on a frozen flow-matching generator learns to map the degraded frame back to the clean one. The degraded image and an optional second modality enter as reference images. No bounding box information is needed.
At inference time (bottom), a degraded image is restored using the adapted generator with $K$ different seeds, and each generation is sent for detection. A weighted box fusion operation keeps objects the seeds agree on while dropping hallucinated objects that inconsistently appear.}
\label{fig:overview}
\end{figure*}

%% file: sec/4_experiments.tex
\section{Experiments}
\label{sec:exp}
\input{tab/main_m3fd}
\input{tab/main_kitti}
\input{tab/main_sr}
\input{tab/main_haze}

To test our framework's performance and robustness, we evaluate it on synthetic haze with infrared (M3FD) or depth (KITTI) as a second modality, on real haze (RTTS), on low resolution (COCO) and on mammography (Sec.~\ref{sec:medical}). Implementation details for this section and further results are in the supplementary material.

\subsection{Setup}
\label{sec:exp_setup}
\paragraph{Datasets.}
M3FD~\cite{liu2022m3fd} has 4,200 aligned RGB and infrared frames with six classes. We test on the 500-frame test split of TaskInfrared~\cite{taskinfrared2026} and train on 1,646 day frames of the rest, with 300 frames for selection. KITTI~\cite{geiger2012kitti} pairs RGB with LiDAR, which we render as a dense depth image. We split it by drive into 5,000 training, 250 selection and 1,291 test frames. RTTS~\cite{li2019reside} has 4,322 real hazy images and is used for testing only. For low resolution we train on 5,000 COCO train2017 frames and test on val2017~\cite{lin2014coco}.
\paragraph{Degradations.}
Haze follows Koschmieder's scattering model~\cite{narasimhan2002vision} on the metric depth of Depth Anything~3 (DA3)~\cite{depthanything3}, with a random haze density and random spatial variation per image. Each M3FD frame is hazed twice with different settings to increase the size of its training set, and each KITTI frame once. All test sets use the densest haze of the training range. The depth reference given to the restorers is the LiDAR, which mimics a real scenario and also differs from the depth used to generate the haze. Low resolution uses the Real-ESRGAN degradation~\cite{wang2021realesrgan} or downscaling by 8.
\paragraph{Detectors.}
Our detectors use YOLO26x~\cite{jocher2026yolo26}, a recent state-of-the-art detector, as their backbone. For M3FD and KITTI we train it on the clean non-test frames of each dataset, and for RGB + IR and RGB + depth we train ICAFusion~\cite{shen2024icafusion} with the same backbone. For COCO and RTTS we use the released COCO-trained YOLO26x, and for COCO also the torchvision Faster R-CNN~\cite{ren2015fasterrcnn} R50-FPN v2 with its released COCO weights. Every detector stays frozen throughout, except in the Label-tuned rows, which fine-tune the detector on degraded frames with their boxes.
\paragraph{Competing methods.}
Dehazers (DCP~\cite{he2011dcp}, CoA~\cite{ma2025coa}, MB-TaylorFormer~\cite{qiu2023mbtaylorformer}, AdaIR~\cite{cui2025adair}, IPC-Dehaze~\cite{fu2025ipcdehaze}, DiffUIR~\cite{zheng2024diffuir}, SelfPromer~\cite{wang2024selfpromer}), infrared-visible fusion and restoration methods (ReCoFuse~\cite{zhang2026recofuse}, DRF-Diff~\cite{drfdiff2026}, TG-ECNet~\cite{tgecnet2025}, IA-SSF~\cite{li2026iassf}) and super-resolution restorers (SwinIR~\cite{liang2021swinir}, EDTR~\cite{kim2025edtr}) all feed the same frozen detectors. Each learned competing method is trained on our training frames with its released recipe, and for every competing method each table shows the better of its released and our trained version, by overall mAP. SelfPromer has no released dehazing model, so its rows are our retraining with its released recipe. OSEDiff~\cite{wu2024osediff} and SUPIR~\cite{yu2024supir} run zero-shot with their released weights.
\paragraph{Training and inference.}
We use FLUX.2-dev~\cite{flux2} as the generative prior. It stays frozen, with its transformer weights in NF4~\cite{dettmers2023qlora} (4-bit) and activations in bfloat16, for both training and inference, and each adapter trains on a single L40S (48 GB). The LoRA~\cite{hu2022lora} has rank 128 (64 for super-resolution) on the attention and MLP layers and is trained with AdamW~\cite{loshchilov2019adamw} at a learning rate of $10^{-4}$ and an effective batch of 4, at native resolution. Each adapter uses the checkpoint chosen on its selection set: step 500 for both M3FD adapters (RGB and RGB + infrared), 3,000 (RGB) and 1,000 (RGB + depth) on KITTI, and 4,000 (Real-ESRGAN) and 6,500 ($\times$8) on COCO. Inference uses 8 denoising steps and $K{=}3$.
\paragraph{Metric and selection.}
mAP$_{50\text{-}95}$, the COCO AP~\cite{lin2014coco} averaged over the ten IoU thresholds from .50 to .95 in steps of .05 and over classes, from pycocotools, and mAP$_{50}$ on RTTS. Checkpoints and thresholds are chosen on the selection sets. $K{=}1$ is the mean over three seeds, and a larger $K$ fuses $K$ restorations (\cref{sec:method_detect}). In~\cref{tab:main_m3fd,tab:main_kitti,tab:main_sr,tab:main_haze}, bold marks the best and underline the second-best value in each column. Small, medium and large objects follow the COCO area bins, under $32^2$, $32^2$ to $96^2$ and over $96^2$ pixels.

\subsection{Main Results}
\label{sec:exp_main}
\begin{figure*}[t]
\centering
\includegraphics[width=\textwidth]{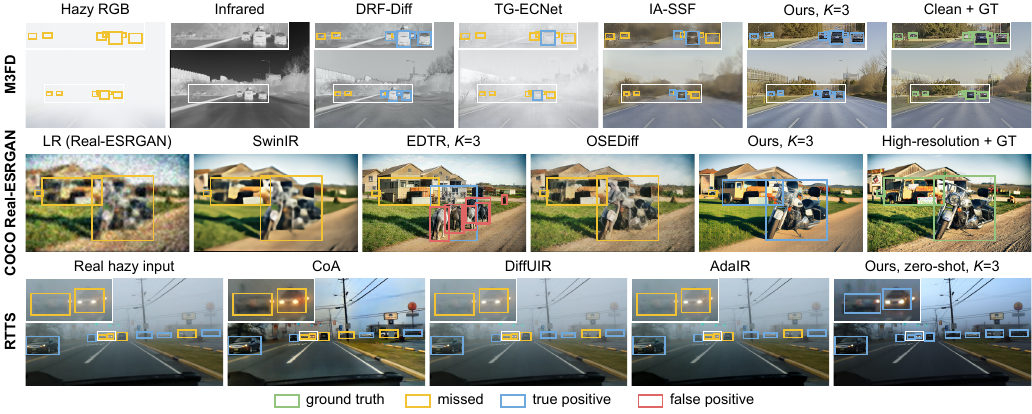}
\caption{\textbf{Qualitative results on M3FD, COCO and RTTS.} Our restorations remove more of the haze and recover sharper details, so the detector finds more of the objects. Each row shows three strong competing methods (on COCO, EDTR is our retrained version) and our fused detections ($K{=}3$, drawn on the first restoration). Insets enlarge the region in the white rectangle.}
\label{fig:qual}
\end{figure*}

\paragraph{One recipe across multiple scenarios.}
In every scenario, a frozen detector scores better on our restorations than on any competing method trained on the same data (\cref{tab:main_m3fd,tab:main_kitti,tab:main_sr}, \cref{fig:qual}). On real haze (RTTS, \cref{tab:main_haze}), no dehazer improves YOLO26x by more than .001 mAP$_{50}$ over the hazy input, while our KITTI adapters, applied zero-shot, raise it from .641 to .667. The lead carries over to fusion detectors. Ours also leads the Label-tuned detector, fine-tuned on the same frames with their boxes, in every setting except M3FD, where the Label-tuned fusion detector ties the clean-trained fusion detector reading our restorations.

\begin{figure}[t]
\centering
\includegraphics[width=\linewidth]{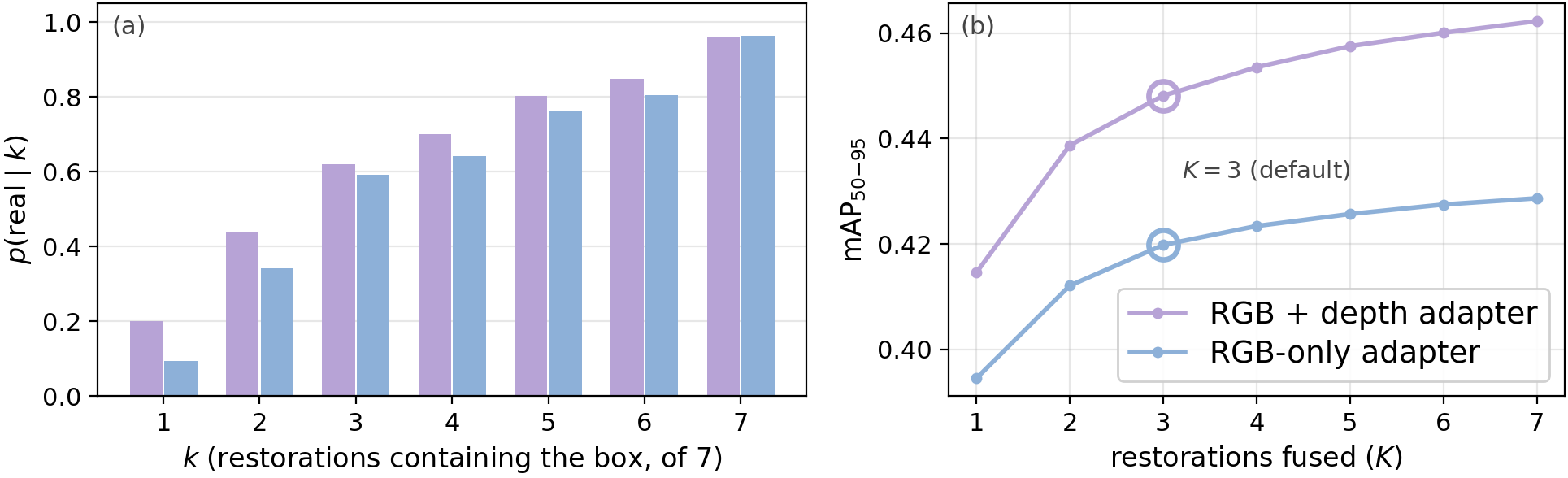}
\caption{\textbf{Agreement between restorations predicts real objects.} KITTI test set, YOLO26x. (a) $p(\text{real} \mid k)$, the share of fused boxes that match a ground-truth object, where $k$ counts the restorations whose own detection of the box scores at least 0.5. (b) mAP$_{50\text{-}95}$, mean over subsets of the seven seeds. The legend in (b) applies to both panels.}
\label{fig:seed_votes}
\end{figure}
\paragraph{The generator's randomness is a strong signal.}
Fusing detections improves accuracy: mAP$_{50\text{-}95}$ rises with every added restoration, with and without a second modality, and with every detector we tested on M3FD, KITTI and COCO, up to the largest $K$ we ran ($K{=}7$ on KITTI, $K{=}5$ on M3FD and COCO). On COCO, EDTR, which adds little noise to its pre-restored input before denoising, gains less from fusion than ours. From $K{=}1$ to $K{=}3$ it adds .008 to .022 mAP$_{50\text{-}95}$, ours .030 to .042. Ours with $K{=}3$ beats a single restoration of the released EDTR, trained on 23 times more frames, and ours further beats it when both use $K{=}5$. This applies to three of the four columns of \cref{tab:main_sr} in both cases, all but Faster R-CNN on Real-ESRGAN. On real haze (RTTS), fusing three restorations raises the mAP$_{50}$ of YOLO26x for both adapters, by up to .021~(\cref{tab:main_haze}).
\paragraph{The second sensor is an informative, usable signal for the prior.}
The RGB-reference and sensor-reference adapters train on the same frames with the same recipe and differ only in that extra signal. Adding the infrared or depth reference raises mAP$_{50\text{-}95}$ (\cref{tab:main_m3fd,tab:main_kitti}), most on M3FD, where the RGB detector goes from .305 with the RGB reference only to .470. Feeding the restorations to a fusion detector raises mAP as well. A small adapter is thus a general recipe for multiple modalities. On real haze, the depth adapter slightly beats the RGB-only adapter~(\cref{tab:main_haze}), although its depth is predicted by Depth Anything~3 from the hazy image itself.
\paragraph{Gains grow as objects shrink.}
Our lead over other methods grows sharply as object size decreases, and is largest for small objects. Moreover, box fusion has a larger relative effect the smaller the object.

\subsection{Agreement between Restorations}
\label{sec:exp_agreement}
$p(\text{real} \mid k)$ rises with $k$ (\cref{fig:seed_votes}a): with the RGB-only adapter and $K{=}7$, $p(\text{real} \mid k{=}1) = 9\%$ and $p(\text{real} \mid k{=}7) = 96\%$. With the RGB + depth adapter, $p(\text{real} \mid k)$ is higher for every $k$ below 7 and equal at $k{=}7$. Boxes found in only one restoration drop from 2,338 to 1,242, and $p(\text{real} \mid k{=}1)$ rises from 9\% to 20\%. The depth reference thus gives the prior information that helps it pinpoint real objects and fill in less.

\subsection{Medical Application}
\label{sec:medical}
\begin{figure}[t]
\centering
\includegraphics[width=\linewidth]{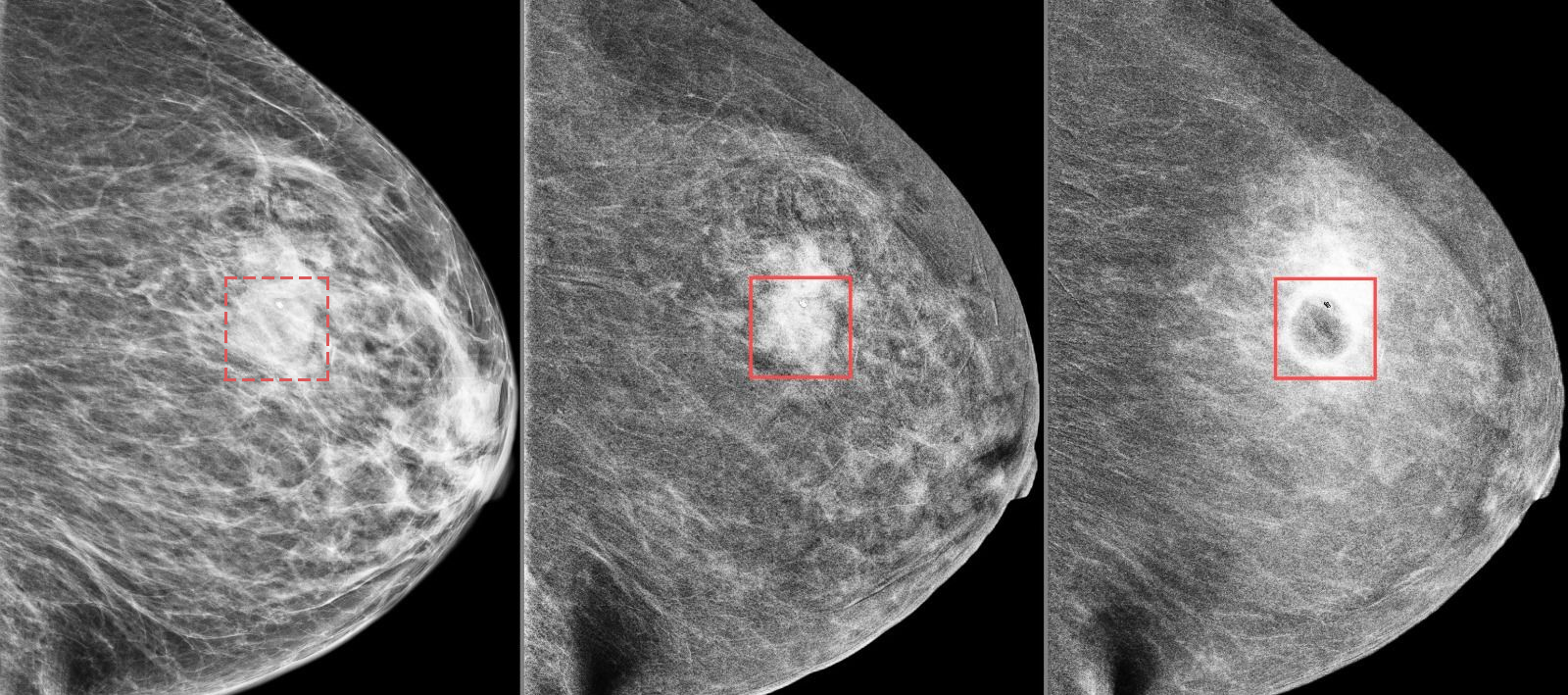}
\caption{\textbf{Mammography.} Left to right: LE image, our synthetic CEM and GT CEM. Red boxes show the detected lesion, and the dashed box shows the lesion missed on the LE image.}
\label{fig:medical}
\end{figure}

\textit{\textbf{Gentection}} also applies beyond natural images. Contrast-enhanced mammography (CEM) highlights breast lesions, but requires injecting an iodinated contrast agent and an additional high-energy exposure on top of its low-energy (LE) image. Earlier work generates CEM from LE with GANs and judges it by image quality and reader studies~\cite{rofena2024virtual}. We instead recreate the CEM image with \textit{\textbf{Gentection}}, treating LE as the degraded input (Fig.~\ref{fig:medical}), and judge it by detection. We train on a proprietary clinical set of 6,000 images, and test on 300 images of the same source, with an unchanged detector. For our tested breast density category B, lesion detection sensitivity at 0.15 false positives per image rises from 36\% on LE to 43\% on our synthetic CEM with one restoration and 59\% with three, close to the 64\% reached on real CEM. Thus, generative priors show a real gain in contrast imaging from the LE image alone, which is close to a standard mammogram, without the contrast agent or the extra exposure.

\subsection{Ablations}
\label{sec:exp_ablation}
To verify the effect of each component of our method, we change one at a time and keep the rest fixed (\cref{tab:ablation}). Without an adapter, the generator is the pretrained FLUX.2-dev, with the same references and $K{=}3$. Training an adapter clearly increases performance for both single- and multi-modality inputs~(\cref{tab:ablation}).
The two other fusion scores also count the number of restorations $n$ that contribute to a cluster. With $\mathcal{C}$ and $s_i$ as in Sec.~\ref{sec:method_detect}, the agreement-weighted noisy-or is $s_{\text{agr}} = \tfrac{n}{K}\bigl(1 - \prod_{i \in \mathcal{C}} (1 - s_i)\bigr)$, and the WBF score~\cite{solovyev2021wbf} is $s_{\text{WBF}} = \tfrac{n}{K}\,\mathrm{mean}_{i \in \mathcal{C}}\, s_i$, the mean score scaled by the share of restorations that agree. Both noisy-or scores perform alike, while the WBF score, which leaves a weak but recurring object at its weak score, still improves over a single restoration, but less so.

\input{tab/ablation}

%% file: tab/main_m3fd.tex
\begin{table*}[t]
\centering
\small
\setlength{\tabcolsep}{3pt}
\resizebox{\ifdim\width>\textwidth\textwidth\else\width\fi}{!}{\begin{tabular}{l c c c@{\hspace{8pt}}>{\columncolor{black!5}[4pt][4pt]}c@{\hspace{8pt}}ccc@{\hspace{8pt}}>{\columncolor{black!5}[4pt][4pt]}c@{\hspace{8pt}}ccc}
\toprule
 & & Box & Train & \multicolumn{4}{c}{RGB det. (YOLO26x)} & \multicolumn{4}{c}{RGB + IR det. (ICAFusion)} \\
\cmidrule(lr){5-8} \cmidrule(lr){9-12}
Method & $K$ & labels & frames & All & small & medium & large & All & small & medium & large \\
\midrule
Clean images & -- & -- & -- & .602 & .457 & .613 & .804 & .643 & .504 & .666 & .822 \\
Hazy input & -- & no & -- & .107 & .005 & .080 & .380 & .371 & .110 & .435 & .666 \\
\midrule
Label-tuned & -- & yes & 3,292 & .303 & .064 & .322 & .636 & \underline{.541} & \textbf{.302} & .621 & .800 \\
\midrule
DCP~\cite{he2011dcp} & -- & no & -- & .201 & .019 & .183 & .568 & .436 & .125 & .510 & .790 \\
ReCoFuse~\cite{zhang2026recofuse} (fused) & -- & no & 3,292 & .193 & .012 & .159 & .573 & .416 & .111 & .478 & .767 \\
ReCoFuse (vis.) & -- & no & 3,292 & .171 & .009 & .124 & .553 & .416 & .103 & .484 & .785 \\
DRF-Diff~\cite{drfdiff2026} & -- & no & 3,292 & .203 & .027 & .213 & .541 & .411 & .133 & .490 & .726 \\
TG-ECNet~\cite{tgecnet2025} & -- & no & 3,292 & .256 & .031 & .233 & .684 & .433 & .132 & .494 & .787 \\
IA-SSF~\cite{li2026iassf} & -- & no & 3,292 & .276 & .038 & .265 & .673 & .455 & .150 & .513 & .801 \\
\midrule
Ours-RGB & 1 & no & 3,292 & .288 & .036 & .269 & .717 & .457 & .155 & .527 & .801 \\
Ours-RGB & 3 & no & 3,292 & .305 & .050 & .289 & .731 & .475 & .173 & .552 & .805 \\
Ours-RGB & 5 & no & 3,292 & .311 & .052 & .297 & .732 & .479 & .179 & .554 & .804 \\
Ours-IR & 1 & no & 3,292 & .429 & .122 & .498 & .791 & .516 & .236 & .613 & .812 \\
Ours-IR & 3 & no & 3,292 & \underline{.470} & \underline{.165} & \underline{.552} & \underline{.796} & .540 & .272 & \textbf{.638} & \underline{.818} \\
Ours-IR & 5 & no & 3,292 & \textbf{.479} & \textbf{.171} & \textbf{.563} & \textbf{.801} & \textbf{.546} & \underline{.290} & \underline{.635} & \textbf{.822} \\
\bottomrule
\end{tabular}}
\caption{\textbf{Comparisons for haze with an infrared reference (M3FD, YOLO26x).} mAP$_{50\text{-}95}$ on the 500 test frames. ReCoFuse (fused) and (vis.) are its fused output and its restored visible image. IA-SSF shows its restored visible image.}
\label{tab:main_m3fd}
\end{table*}

%% file: tab/main_kitti.tex
\begin{table*}[t]
\centering
\small
\setlength{\tabcolsep}{3pt}
\resizebox{\ifdim\width>\textwidth\textwidth\else\width\fi}{!}{\begin{tabular}{l c c c@{\hspace{8pt}}>{\columncolor{black!5}[4pt][4pt]}c@{\hspace{8pt}}ccc@{\hspace{8pt}}>{\columncolor{black!5}[4pt][4pt]}c@{\hspace{8pt}}ccc}
\toprule
 & & Box & Train & \multicolumn{4}{c}{RGB det. (YOLO26x)} & \multicolumn{4}{c}{RGB + depth det. (ICAFusion)} \\
\cmidrule(lr){5-8} \cmidrule(lr){9-12}
Method & $K$ & labels & frames & All & small & medium & large & All & small & medium & large \\
\midrule
Clean images & -- & -- & -- & .524 & .185 & .525 & .647 & .506 & .179 & .509 & .591 \\
Hazy input & -- & no & -- & .125 & .004 & .061 & .350 & .396 & .104 & .385 & .543 \\
\midrule
Label-tuned & -- & yes & 5,000 & .364 & .057 & .331 & .612 & .433 & .115 & .429 & .585 \\
\midrule
\multicolumn{4}{l}{\textit{Dehazers}} & & & & & & & & \\
DCP~\cite{he2011dcp} & -- & no & -- & .245 & .022 & .182 & .549 & .439 & .123 & .425 & \textbf{.593} \\
CoA~\cite{ma2025coa} & -- & no & 5,000 & .345 & .036 & .305 & .607 & .431 & .094 & .421 & .584 \\
MB-TaylorFormer~\cite{qiu2023mbtaylorformer} & -- & no & 5,000 & .344 & .039 & .302 & .606 & .451 & .113 & .446 & .580 \\
AdaIR~\cite{cui2025adair} & -- & no & 5,000 & .369 & .050 & .333 & .620 & .460 & .115 & .456 & \underline{.590} \\
IPC-Dehaze~\cite{fu2025ipcdehaze} & -- & no & 5,000 & .387 & .046 & .357 & .639 & .453 & .111 & .449 & .589 \\
DiffUIR~\cite{zheng2024diffuir} & -- & no & 5,000 & .281 & .032 & .227 & .566 & .443 & .114 & .438 & .571 \\
\midrule
\multicolumn{4}{l}{\textit{Depth-based}} & & & & & & & & \\
SelfPromer~\cite{wang2024selfpromer} & -- & no & 5,000 & .391 & .067 & .360 & .626 & .460 & .120 & .456 & .588 \\
\midrule
Ours-RGB & 1 & no & 5,000 & .396 & .053 & .367 & \textbf{.643} & .448 & .108 & .442 & \underline{.590} \\
Ours-RGB & 3 & no & 5,000 & .421 & .072 & .401 & .633 & .467 & .128 & .466 & .578 \\
Ours-RGB & 5 & no & 5,000 & .428 & .077 & .413 & .636 & .473 & .135 & .472 & .578 \\
Ours-D & 1 & no & 5,000 & .425 & .072 & .403 & \underline{.642} & .462 & .122 & .459 & .588 \\
Ours-D & 3 & no & 5,000 & \underline{.454} & \textbf{.099} & \underline{.438} & .638 & \underline{.483} & \underline{.145} & \underline{.482} & .576 \\
Ours-D & 5 & no & 5,000 & \textbf{.459} & \underline{.098} & \textbf{.448} & .635 & \textbf{.486} & \textbf{.148} & \textbf{.487} & .573 \\
\bottomrule
\end{tabular}}
\caption{\textbf{Haze with a depth reference (KITTI, YOLO26x).} mAP$_{50\text{-}95}$ on 1,291 test frames.}
\label{tab:main_kitti}
\end{table*}

%% file: tab/main_sr.tex
\begin{table*}[t]
\centering
\small
\providecommand{\twoh}[2]{\begin{tabular}[b]{@{}c@{}}#1\\#2\end{tabular}}
\setlength{\tabcolsep}{4pt}
\resizebox{\ifdim\width>\textwidth\textwidth\else\width\fi}{!}{\begin{tabular}{l c c c c c c c c}
\toprule
& & & & \multicolumn{2}{c}{YOLO26x} & & \multicolumn{2}{c}{Faster R-CNN R50$^*$} \\
\cmidrule(lr){5-6} \cmidrule(lr){8-9}
& & & & Real-ESRGAN & $\times$8 downscale & & Real-ESRGAN & $\times$8 downscale \\
Method & $K$ & \twoh{Box}{labels} & \twoh{Train}{frames} & mAP$_{50\text{-}95}$ & mAP$_{50\text{-}95}$ &  & mAP$_{50\text{-}95}$ & mAP$_{50\text{-}95}$ \\
\midrule
High-resolution images & -- & -- & -- & .552 & .552 &  & .456 & .456 \\
Low-resolution input, upsampled & -- & no & -- & .062 & .268 &  & .030 & .150 \\
\midrule
SwinIR~\cite{liang2021swinir} & -- & no & 5,000 & .131 & .299 &  & .078 & .185 \\
EDTR~\cite{kim2025edtr} (retrained) & 1 & yes$^*$ & 5,000 & .208 & .372 &  & .187 & .315 \\
EDTR (retrained) & 3 & yes$^*$ & 5,000 & .230 & .380 &  & .209 & .326 \\
EDTR (retrained) & 5 & yes$^*$ & 5,000 & .237 & .383 &  & .215 & .329 \\
\midrule
Label-tuned & -- & yes & 5,000 & .111 & .285 &  & .081 & .214 \\
\midrule
Ours & 1 & no & 5,000 & .226 & .429 &  & .188 & .360 \\
Ours & 3 & no & 5,000 & .268 & \underline{.459} &  & .228 & \underline{.392} \\
Ours & 5 & no & 5,000 & \textbf{.282} & \textbf{.467} &  & .242 & \textbf{.401} \\
\midrule
\multicolumn{9}{l}{\textit{Large training sets}} \\
EDTR (released) & 1 & yes$^*$ & 117k & .263 & .362 &  & .235 & .315 \\
EDTR (released) & 3 & yes$^*$ & 117k & .274 & .371 &  & \underline{.246} & .327 \\
EDTR (released) & 5 & yes$^*$ & 117k & \underline{.277} & .375 &  & \textbf{.250} & .330 \\
OSEDiff~\cite{wu2024osediff} & -- & no & 95k & .195 & .328 &  & .173 & .285 \\
SUPIR~\cite{yu2024supir} & -- & no & 20M & .170 & .308 &  & .153 & .269 \\
\bottomrule
\end{tabular}}
\caption{\textbf{Super-resolution on COCO val2017.} Each retrained method is trained separately on each degradation. EDTR trains on and restores the output of SwinIR trained on the same degradation. The released models (EDTR released, OSEDiff and SUPIR) are trained for $\times$4 Real-ESRGAN-type degradations, so $\times$8 downscaling is partly outside their training distribution, and OSEDiff and SUPIR are also not trained on COCO. $^*$Detector in the loop: the EDTR restorer gets no box loss, but its loss comes from two Faster R-CNN R50s, one of which EDTR co-trains with boxes.}
\label{tab:main_sr}
\end{table*}

%% file: tab/main_haze.tex
\begin{table}[t]
\centering
\small
\setlength{\tabcolsep}{5pt}
\resizebox{\ifdim\width>\linewidth\linewidth\else\width\fi}{!}{\begin{tabular}{l c >{\columncolor{black!5}[4pt][4pt]}c ccc}
\toprule
 & & \multicolumn{4}{c}{YOLO26x mAP$_{50}$} \\
\cmidrule(lr){3-6}
Method & $K$ & All & small & medium & large \\
\midrule
Hazy input & -- & .641 & .337 & .694 & .833 \\
\midrule
DCP~\cite{he2011dcp} & -- & .634 & .328 & .688 & .829 \\
CoA~\cite{ma2025coa} & -- & .641 & .339 & .691 & .834 \\
MB-TaylorFormer~\cite{qiu2023mbtaylorformer} & -- & .640 & .339 & .691 & .834 \\
AdaIR~\cite{cui2025adair} & -- & .642 & .340 & .694 & .834 \\
IPC-Dehaze~\cite{fu2025ipcdehaze} & -- & .638 & .343 & .693 & .823 \\
DiffUIR~\cite{zheng2024diffuir} & -- & .641 & .342 & .693 & .832 \\
SelfPromer~\cite{wang2024selfpromer} & -- & .601 & .287 & .653 & .812 \\
\midrule
Ours-RGB & 1 & .646 & .343 & .701 & .836 \\
Ours-RGB & 3 & \underline{.663} & \underline{.360} & \underline{.721} & \textbf{.846} \\
Ours-D & 1 & .646 & .340 & .705 & .834 \\
Ours-D & 3 & \textbf{.667} & \textbf{.363} & \textbf{.726} & \underline{.845} \\
\bottomrule
\end{tabular}}
\caption{\textbf{Real haze (RTTS).} mAP$_{50}$ on all 4,322 images, \textbf{difficult boxes included}. Ours-D and SelfPromer use DA3 depth. Every other competing method uses its released weights.}
\label{tab:main_haze}
\end{table}

%% file: tab/ablation.tex
\begin{table}[t]
\centering
\small
\resizebox{\linewidth}{!}{\begin{tabular}{l cc cc}
\toprule
& \multicolumn{2}{c}{RGB detector} & \multicolumn{2}{c}{RGB + depth detector} \\
\cmidrule(lr){2-3}\cmidrule(lr){4-5}
Variant & mAP$_{50\text{-}95}$ & $\Delta$ vs.\ full & mAP$_{50\text{-}95}$ & $\Delta$ vs.\ full \\
\midrule
Full method (adapter, RGB + depth ref.) & .454 & -- & .483 & -- \\
\midrule
\multicolumn{5}{l}{\textit{Adapter}} \\
No adapter, RGB + depth ref. & .409 & $-$.045 & .454 & $-$.029 \\
No adapter, RGB ref. only & .385 & $-$.069 & .446 & $-$.037 \\
\midrule
Adapter, RGB ref. only & .421 & $-$.033 & .467 & $-$.016 \\
\midrule
\multicolumn{5}{l}{\textit{Number of restorations}} \\
$K{=}1$ (mean of three seeds) & .425 & $-$.029 & .462 & $-$.021 \\
$K{=}5$ & .459 & $+$.005 & .486 & $+$.003 \\
$K{=}7$ & .462 & $+$.008 & .487 & $+$.004 \\
\midrule
\multicolumn{5}{l}{\textit{Fusion score}} \\
Agreement-weighted noisy-or & .455 & $+$.001 & .483 & .000 \\
WBF score & .450 & $-$.004 & .470 & $-$.013 \\
\bottomrule
\end{tabular}}
\caption{\textbf{Ablations on KITTI.} Hazy test set, $K{=}3$ unless stated. Detectors: YOLO26x (RGB) and ICAFusion with YOLO26x (RGB + depth). Fusion-score rows replace the plain noisy-or.}
\label{tab:ablation}
\end{table}

%% file: sec/5_conclusion.tex
\section{Conclusion}
\label{sec:conclusion}
We present \textbf{\textit{Gentection}}, a robust framework that restores images for detection across degradation types and sensor modalities. It uses a pretrained generative prior's knowledge through an adapter trained on a small training set, letting one recipe restore across different settings. Since a generator reports no boxes or confidence, we further treat its noise as a signal: fusing detections across restorations that differ only in their initial noise lets the prior's knowledge of objects inform detection.

\paragraph{Limitations.} Agreement does not remove every invented object: an object that several restorations invent in the same place survives fusion. Fusing the restorations also averages their boxes, which can loosen the boxes of objects found in every restoration and cost some accuracy at the strict IoU thresholds of mAP$_{50\text{-}95}$. Our depth reference is a LiDAR recorded in clear weather, whereas real haze also degrades LiDAR~\cite{bijelic2020seeing}, so the gain from the depth reference may be smaller in practice.

%% file: sec/X_suppl.tex
{\setcounter{tocdepth}{2}\tableofcontents}

\section{Datasets and Degradations}
\label{sec:supp_data}
\subsection{Datasets and Splits}
\paragraph{M3FD.} M3FD~\mbox{\cite{liu2022m3fd}} has 4,200 aligned RGB and infrared frames. We test on the 500-frame test split of TaskInfrared~\mbox{\cite{taskinfrared2026}}. Our adapters train on 1,646 clear day frames at the native $1024{\times}768$ resolution, taken from the remaining frames, each hazed twice with fixed draws (3,292 pairs). Frames with a real degradation, such as smoke or fog, are left out, since it differs from ours. The selection set holds 300 other frames. No frame appears in two splits.

\paragraph{KITTI.} KITTI~\mbox{\cite{geiger2012kitti}} has 7,481 frames with LiDAR. Whole recording drives go to training (5,000 frames from 107 drives), selection (250 frames from 10 drives) and test (all 1,291 frames of 21 drives), balancing the class shares and the number and type of objects per frame of the three splits, so no drive appears in two splits. Each training frame is hazed once with a fixed draw.

\paragraph{COCO.} Both super-resolution adapters train on the same 5,000 COCO train2017 frames~\mbox{\cite{lin2014coco}}, selected so that rare classes are represented as well. The test set is the 4,952 val2017 frames. Checkpoints are selected on train2017 frames outside the training set. The Real-ESRGAN setting uses the degradation of Real-ESRGAN~\mbox{\cite{wang2021realesrgan}}, applied as in EDTR~\mbox{\cite{kim2025edtr}}.

\paragraph{RTTS.} RTTS~\mbox{\cite{li2019reside}} has 4,322 real hazy photographs with boxes of five classes and is used for testing only. Our KITTI adapters are applied to it without further training.

\paragraph{Mammography.} The mammography dataset and the lesion detector are proprietary. The adapter trains on 6,000 pairs of low-energy and contrast-enhanced images and is tested on 300 other images, with the detector unchanged.

\subsection{Haze Operator}
\label{sec:supp_haze}
\begin{figure*}[t]
\centering
\includegraphics[width=\textwidth]{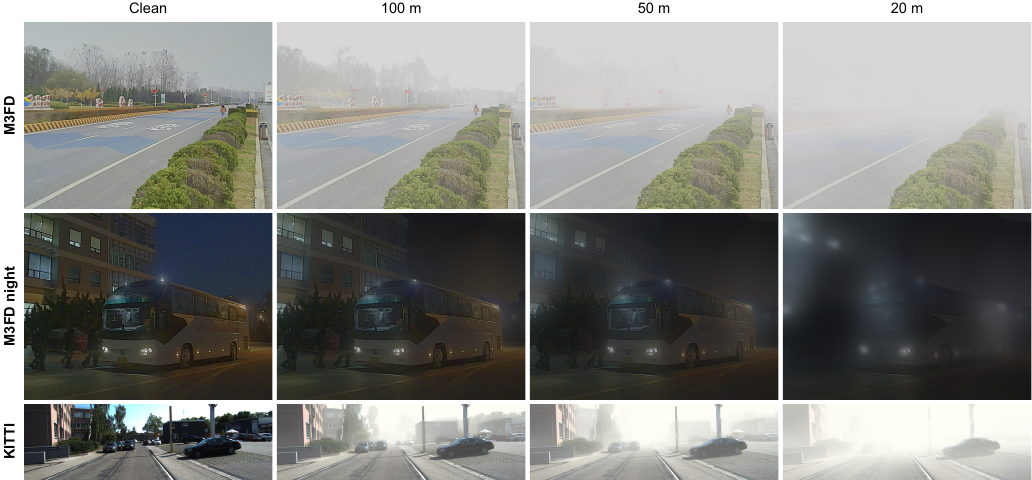}
\caption{\textbf{Haze at different visibilities.} Three test frames (M3FD, M3FD night and KITTI) hazed by our operator at visibilities of 100\,m, 50\,m and 20\,m, with every other random parameter fixed. The night frame uses the night version of the operator.}
\label{fig:supp_haze_ladder}
\end{figure*}
\begin{figure*}[t]
\centering
\includegraphics[width=\textwidth]{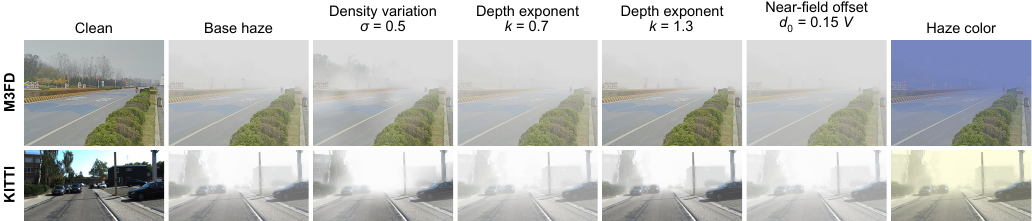}
\caption{\textbf{Random factors of the haze.} One test frame per dataset. The base haze is the standard model ($\sigma = 0$, $k = 1$, $d_0 = 0$) at a visibility of 50\,m with an untinted haze color. Each of the following columns changes one factor of the base haze to the value in its title.}
\label{fig:supp_haze_factors}
\end{figure*}
\paragraph{Model.} A hazy image $I$ is formed from the clean image $J$ by Koschmieder's scattering model~\mbox{\cite{narasimhan2002vision}}:
\begin{equation}
I(x) = J(x)\,t(x) + A\,(1 - t(x)), \quad t(x) = e^{-\tau(x)},
\end{equation}
where $x$ is a pixel position, $A$ the color of the haze, $t$ the transmission and $\tau$ the optical depth, the amount of haze between the camera and the scene. In the standard model the haze has a constant density $\beta$, and the optical depth is the density times the depth $d$, $\tau(x) = \beta\,d(x)$. We set the density through the visibility $V$, the distance at which an object keeps 5\% of its contrast against the haze: requiring $t = 0.05$ at $d = V$ gives $\beta = -\ln(0.05) / V$. The depth is the metric depth of Depth Anything~3 (DA3)~\mbox{\cite{depthanything3}}.

\paragraph{Random factors.} Our operator keeps the form of the standard model, a density times a distance:
\begin{equation}
\begin{aligned}
\tau(x) &= \beta(x)\,\hat{d}(x), \\
\beta(x) &= \beta\,e^{\sigma n(x) - \sigma^2/2}, \\
\hat{d}(x) &= V \Bigl(\frac{d(x) + d_0}{V}\Bigr)^{k}.
\end{aligned}
\end{equation}
The density $\beta(x)$ is the mean density $\beta$ times a spatial variation term, built from a smooth random field $n$ of zero mean and unit variance (the term $-\sigma^2/2$ keeps the mean at $\beta$). The effective distance $\hat{d}(x)$ sets how the haze changes with depth. For $\sigma = 0$, $k = 1$ and $d_0 = 0$ this is the standard model. Five factors are drawn independently for every image (\cref{fig:supp_haze_factors}). (1) The visibility $V$, which sets the mean density $\beta$, is drawn between 20 and 400\,m, uniformly in $\log V$ (\cref{fig:supp_haze_ladder}). (2) The density variation $\sigma \sim U(0, 0.5)$ sets how strongly the density varies across the image. (3) The depth exponent $k \sim U(0.7, 1.3)$ bends how the haze grows with depth around the visibility distance: $k < 1$ thickens the haze in front of it and thins it behind, $k > 1$ the opposite. (4) The near-field offset $d_0$ of up to 15\% of the visibility, $d_0 \sim U(0, 0.15)\,V$, is added to the depth, so that objects near the camera are hazed as well. (5) The haze color $A$ is drawn from the haze colors of the real hazy images of RESIDE~\mbox{\cite{li2019reside}}, estimated with the dark channel prior~\mbox{\cite{he2011dcp}}.

\paragraph{Training and test haze.} In training, the visibility of each image is bounded from below, which keeps the haze from becoming too intense for the models to train on. The bound is computed in advance from the depth and the other drawn factors, so each image is hazed only once. The synthetic test sets, like the training and selection sets, are hazed once with a fixed seed and stored, so every method restores the same images. Their visibility is fixed at 20\,m, the densest of the training range, and the other factors stay random.

\paragraph{Night frames.} The night frames of M3FD use a night version of the operator with the same transmission. Its haze is lit by the lamps of the scene and not by the sky, so its color is dark and follows the light sources of the image (\cref{fig:supp_haze_ladder}).

\section{Training and Inference of Our Method}
\label{sec:supp_recipe}
We use one method, simple to use and easy to train, across the different degradations and modalities.

\paragraph{Model and prompt.} We use the FLUX.2-dev transformer~\mbox{\cite{flux2}}, frozen, with its weights in NF4~\mbox{\cite{dettmers2023qlora}} and activations in bfloat16. The text encoder is not loaded: each adapter uses one fixed prompt whose embedding is computed once. The haze adapters use ``Remove all fog, mist and atmospheric scattering from this photograph. Restore perfect visibility with sharp details, natural colors and the original lighting. Keep every object exactly in place.'' and the super-resolution adapters use ``high resolution, Ultra-sharp photograph with crisp details and fine textures.'' In our preliminary experiments, describing the reference in the prompt made no difference, so one fixed prompt per task suffices.

\paragraph{Adapter.} The LoRA~\mbox{\cite{hu2022lora}} has rank 128 (64 for super-resolution), alpha equal to the rank and no dropout. It adapts 144 linear layers, in the attention and feed-forward parts of every transformer block.

\paragraph{References.} In the rotary position embedding, the image being generated has image index 0, the degraded RGB reference 10 and the second modality, when present, 20.

\paragraph{Optimization.} AdamW~\mbox{\cite{loshchilov2019adamw}} with a learning rate of $10^{-4}$, 100 warm-up steps, weight decay 0.01 and an effective batch of 4. The loss is the flow-matching loss~\mbox{\cite{lipman2023flow}}.

\paragraph{RGB-reference withholding.} On M3FD~\mbox{\cite{liu2022m3fd}} the whole RGB reference is dropped with probability 0.15 and rectangular patches of it are blacked with probability 0.30. On KITTI~\mbox{\cite{geiger2012kitti}} the whole reference is blacked with probability 0.15. The RGB-only adapters use no withholding.

\paragraph{Training length.} On M3FD the RGB + IR adapter trains for 1,500 steps and the RGB-only adapter for 2,500. Both KITTI adapters train for 3,000 steps. The COCO Real-ESRGAN adapter trains for 4,500 steps and the $\times$8 adapter for 6,500. The chosen steps are in~\cref{tab:supp_times}.

\paragraph{Inference.} 8 denoising steps from pure noise, with $K{=}3$ restorations from different seeds. On an L40S, restoration takes 8.5 to 11.5\,s on COCO, 17 to 25\,s on KITTI and 27 to 41\,s on M3FD. The time grows with the image size and with the second reference. Peak memory is under 22\,GB, so every adapter fits a 24\,GB card, and the $K$ restorations are independent and can run in parallel. On a B200 it takes 2.1 to 2.8\,s, 2.9 to 4.1\,s and 4.5 to 6.7\,s. For comparison, SUPIR~\mbox{\cite{yu2024supir}}, another restorer built on a large diffusion prior, takes 14.7 to 15.2\,s on COCO on an L40S.

\section{Competing Methods}
\label{sec:supp_competing}
\subsection{Training Times}
\label{sec:supp_times}
Our adapters train briefly (\cref{tab:supp_times}). On M3FD and KITTI the chosen checkpoints are at 500 to 3,000 steps, since the prior readily uses the references to restore the image. For super-resolution, longer training helped the restoration (4,000 and 6,500 steps). Up to the chosen checkpoint, Ours-IR needs 2.5 to 3.9 times less training time than the competing methods on M3FD and Ours-D 1.5 to 7.4 times less on KITTI. The Real-ESRGAN adapter needs 1.9 times less than EDTR. At inference, the competing methods take 0.01 to 4.5\,s per image on an L40S, except SUPIR, which takes 14.7 to 15.2\,s.
\input{tab/supp_times}

\subsection{Released and Retrained Versions}
The competing methods as released and as retrained on our pairs are compared in~\cref{tab:supp_released_vs_trained}, where the retrained version is ahead in every cell.
\input{tab/supp_released_vs_trained}

\subsection{Training Recipes}
\label{sec:supp_recipes}
\paragraph{Shared protocol.} We give each competing method every advantage its recipe allows. They are trained using the authors' released code and recipe on our training pairs and start from the authors' released weights, except where noted below. The checkpoint is chosen on our selection set or is the final one, as in the authors' code. For IA-SSF~\mbox{\cite{li2026iassf}}, CoA~\mbox{\cite{ma2025coa}}, AdaIR~\mbox{\cite{cui2025adair}}, IPC-Dehaze~\mbox{\cite{fu2025ipcdehaze}} and EDTR~\mbox{\cite{kim2025edtr}} at $\times$8 we extended the released schedule, which is shorter than our adapter's training, to match our adapter's full training time (\cref{tab:supp_times}). We also trained the released schedule and report the run that scores higher on the test set, an oracle choice that our adapters do not get. IPC-Dehaze has only the extended run. MB-TaylorFormer~\mbox{\cite{qiu2023mbtaylorformer}} and DiffUIR~\mbox{\cite{zheng2024diffuir}} are fine-tuned for about our adapter's full training time, as their full schedules are several times longer.

\paragraph{Method-specific changes.} SelfPromer~\mbox{\cite{wang2024selfpromer}} is prompted with the LiDAR depth that our adapter receives, in place of its estimated depth, and restores in one pass (a second pass, as in its released test code, scored lower on the test set). DRF-Diff~\mbox{\cite{drfdiff2026}} is trained from scratch with the released recipe, since its released weights model blur, noise and downsampling and not haze.

\section{Detector Training}
\label{sec:supp_detectors}
The detectors stand for the detector a user is already using for the clean domain. They are trained once on clean frames and never see degraded images or their labels.

\paragraph{RGB detectors.} For M3FD and KITTI we fine-tune YOLO26x~\mbox{\cite{jocher2026yolo26}} from its COCO weights on clean frames for 60 epochs. We use AdamW~\mbox{\cite{loshchilov2019adamw}} with a learning rate of $5{\times}10^{-5}$ that decays linearly to 1\% of its value and the default Ultralytics~\mbox{\cite{ultralytics}} augmentation. The M3FD detector trains on 2,811 frames outside the test set, the selection set and near-duplicates of selection frames. The KITTI detector trains on the 5,000 training frames. We keep the epoch with the best validation mAP on clean held-out frames: the 300 selection frames on M3FD, and 500 frames on KITTI that include the 250 selection frames.

\paragraph{Fusion detectors.} For RGB + IR and RGB + depth we use ICAFusion~\mbox{\cite{shen2024icafusion}}, a standard baseline for RGB + infrared detection~\mbox{\cite{guo2024damsdet,zhang2024e2emfd}}, with YOLO26x as its backbone. Each modality has its own YOLO26x backbone, the cross-attention blocks of ICAFusion fuse the two feature maps at the three scales of the backbone, and the fused maps feed one YOLO26x neck and head. The detector starts from the RGB detector above and, for the second backbone, from a YOLO26x trained in the same way on the second modality alone. It is then trained for 60 epochs on the same frames. For each dataset we tried several training recipes and use the one scoring best. On M3FD it is the recipe of ICAFusion (SGD with a learning rate of 0.01 and a cosine schedule). On KITTI it is the recipe of the RGB detector with the RGB input set to zero for half of the training images. The second modality is always clean, in training and at test time.

\paragraph{Label-tuned detectors.} Each Label-tuned detector starts from the clean detector with the same inputs and is fine-tuned on the degraded training frames of the adapters with their boxes, for 60 epochs with the recipe of the RGB detector. The fusion versions also set the RGB input to zero for half of the training images. We keep the epoch with the best validation mAP on the hazy selection set. On COCO, YOLO26x and Faster R-CNN~\mbox{\cite{ren2015fasterrcnn}} start from their released COCO weights and are fine-tuned on the 5,000 degraded training frames for 60 epochs, separately for each degradation. YOLO26x uses the recipe above, and Faster R-CNN uses the detector update of EDTR~\mbox{\cite{kim2025edtr}}. We keep the checkpoint with the best mAP$_{50\text{-}95}$ on 1,000 other degraded train2017 frames.

\section{Additional Results}
\label{sec:supp_more}
\input{tab/supp_m3fd_dist}
\input{tab/supp_kitti_dist}
\begin{table*}[t]
\centering
\setlength{\tabcolsep}{3pt}
\input{tab/supp_rtts_all}
\caption{\textbf{Real haze (RTTS), six detectors.} \Cref{tab:main_haze} of the paper with six detectors. mAP$_{50}$ and mAP$_{50\text{-}95}$ on all 4,322 images, difficult boxes included.}
\label{tab:rtts_all}
\end{table*}
As in the paper, all results are on the test sets: 500 M3FD and 1,291 KITTI frames with synthetic haze at the densest setting of the training range, the 4,952 COCO val2017 frames at low resolution and the 4,322 real hazy RTTS images.
\subsection{Results by Object Distance}
\label{sec:supp_dist}
Our lead is larger on distant objects.~\cref{tab:supp_m3fd_dist} and~\cref{tab:supp_kitti_dist} split the results of~\cref{tab:main_m3fd,tab:main_kitti} of the paper by object distance. With the RGB detector on KITTI, Ours-D ($K{=}3$) leads the best competing method by .087 at 20 to 40\,m and .086 beyond 40\,m, relative gains of 25\% and 88\%. Below 20\,m, where the haze is thin, it is on par with it. On M3FD, Ours-IR ($K{=}3$) leads the best competing method by .096, .212 and .205 in the three ranges, relative gains of 16\% and 59\% in the first two and 4.7 times its score beyond 40\,m. With the RGB detector, our adapters also lead the Label-tuned detector, which is trained with box labels, in every range on both datasets.

On M3FD the distance of a box is the median DA3 depth inside it, the same depth that generated the haze, so distant objects are also the most heavily hazed. On KITTI it is the median LiDAR depth inside the box.

\subsection{Real Haze with Six Detectors}
\label{sec:supp_rtts_detectors}
The gain on real haze translates to other detectors.~\cref{tab:rtts_all} repeats~\cref{tab:main_haze} of the paper with six detectors. Ours-D ($K{=}3$) has the best mAP$_{50}$ with all six, raising it over the hazy input by .026 (YOLO26x) to .088 (YOLOv8n), and an Ours-D row has the best mAP$_{50\text{-}95}$ in every column. Five detectors, YOLO26x, Faster R-CNN R50~\mbox{\cite{ren2015fasterrcnn}}, RetinaNet R50~\mbox{\cite{lin2017focal}}, YOLOX-s~\mbox{\cite{ge2021yolox}} and YOLOv8n~\mbox{\cite{ultralytics}}, are trained on COCO, and YOLOv3~\mbox{\cite{redmon2018yolov3}} on PASCAL VOC~\mbox{\cite{everingham2010voc}} (the released checkpoint of WARLearn~\mbox{\cite{agarwal2025warlearn}}). Each competing method is in the version that~\cref{tab:main_haze} of the paper uses.

\subsection{Agreement with the Fusion Detector}
\begin{figure}[!ht]
\centering
\includegraphics[width=\linewidth]{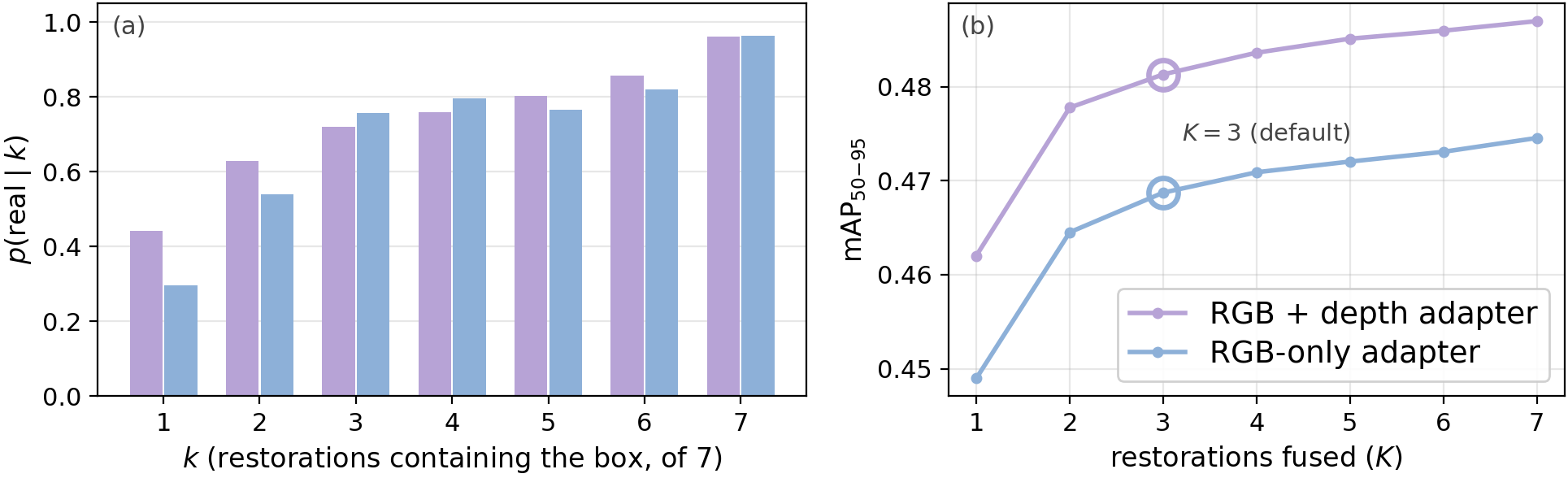}
\caption{\textbf{Agreement with the RGB + depth detector.} Same as~\cref{fig:seed_votes} of the paper, with the RGB + depth detector (ICAFusion~\mbox{\cite{shen2024icafusion}}).}
\label{fig:seed_votes_weighted}
\end{figure}

The trend of~\cref{fig:seed_votes} of the paper holds with the fusion detector as well (\cref{fig:seed_votes_weighted}): the more restorations contain a box, the more likely it is real (a), and fusing more restorations raises mAP$_{50\text{-}95}$ (b). Boxes that few restorations contain are real more often than with the RGB detector, since the fusion detector also sees the second modality.

\section{Additional Qualitative Results}
\label{sec:supp_qual}
\subsection{Prior Only vs.\ Our Adapter}
\begin{figure*}[t]
\centering
\includegraphics[width=\textwidth]{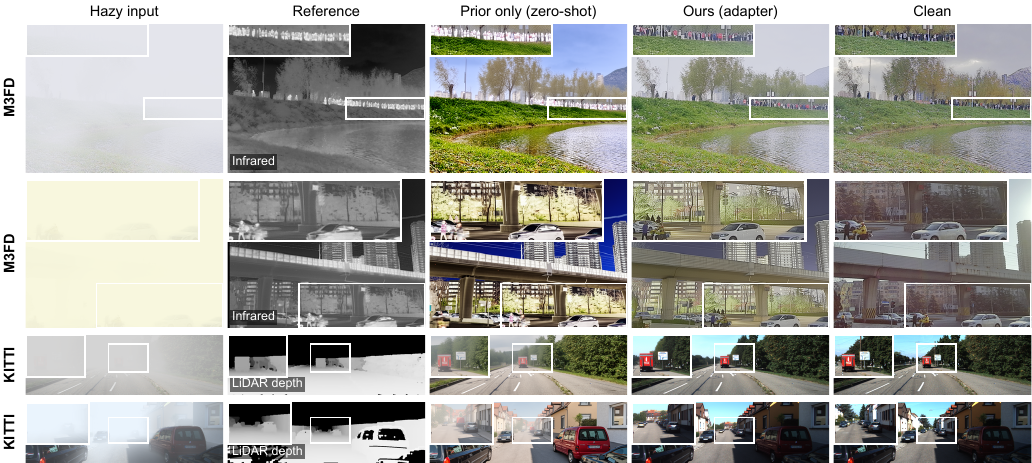}
\caption{\textbf{Prior only vs our adapter.} Rows 1--2: M3FD with the infrared reference. Rows 3--4: KITTI with the LiDAR depth reference, with pixels without a LiDAR return shown in black. One restoration per method. Insets enlarge the region in the white rectangle.}
\label{fig:zs_vs_adapter}
\end{figure*}

\Cref{fig:zs_vs_adapter} compares the frozen prior without the adapter and with it. Without the adapter the prior uses the reference imprecisely. It carries the look of the other modality into the RGB image (rows 1--2), fills in content that is not in the scene (the hallucinated truck in row 4) and leaves part of the haze (rows 3--4). The adapter teaches the prior both how the degradation affects the image and how to follow the input more closely and fill in less, so it hallucinates less, keeps the colors of the clean frame and clears more of the haze.
\subsection{Restorations from Different Seeds and Their Fusion}
\begin{figure*}[t]
\centering
\includegraphics[width=0.8\textwidth]{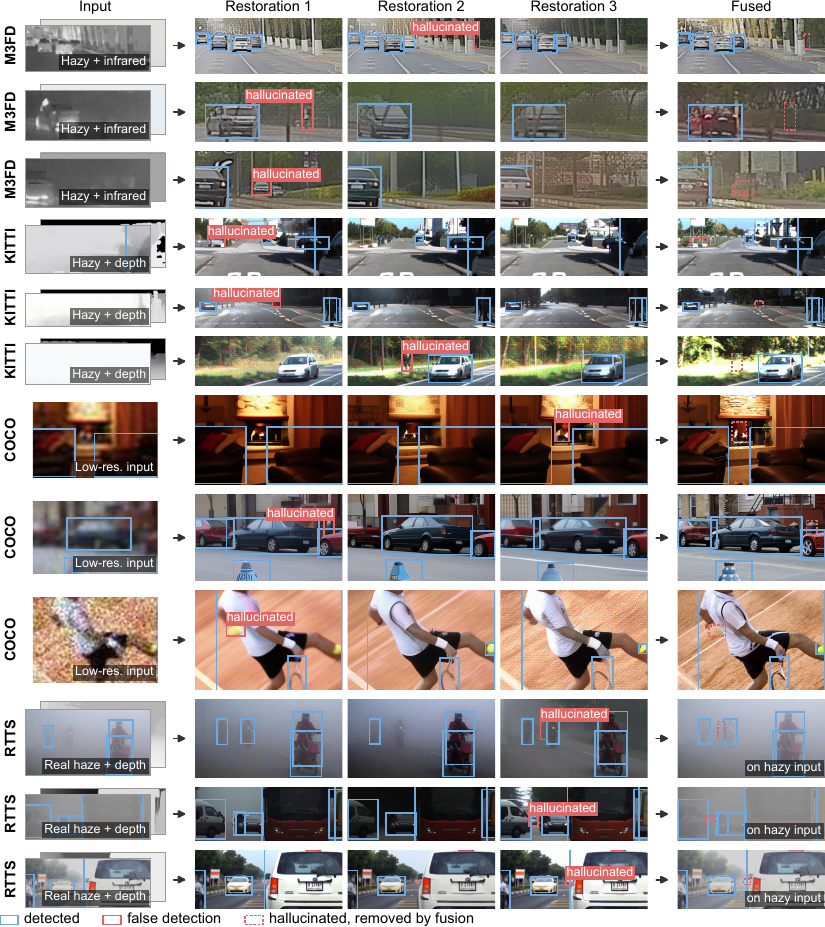}
\caption{\textbf{Restorations from different seeds and their fusion}, as in Fig.~1 of the paper, on M3FD and KITTI (synthetic haze, RGB + infrared and RGB + depth inputs), COCO (low resolution, Real-ESRGAN degradation, RGB input) and RTTS (real haze, RGB + depth input, our KITTI adapter). In each row one restoration invents an object that is not in the scene (tagged). The object that the fusion ($K{=}3$) drops is dashed. Fused detections are drawn on the clean frame, and on the hazy photograph for RTTS, which has no clean frame. Blue: detected. Red: false detection.}
\label{fig:supp_seed_fusion}
\end{figure*}

\Cref{fig:supp_seed_fusion} extends~\cref{fig:teaser} of the paper to all four datasets. The fused detections ($K{=}3$) lift objects agreed on by multiple restorations while dropping the object one restoration hallucinated. This also helps detect real objects that a restoration misses.
\subsection{Comparisons with the Competing Methods}
\begin{figure*}[t]
\centering
\includegraphics[width=\textwidth]{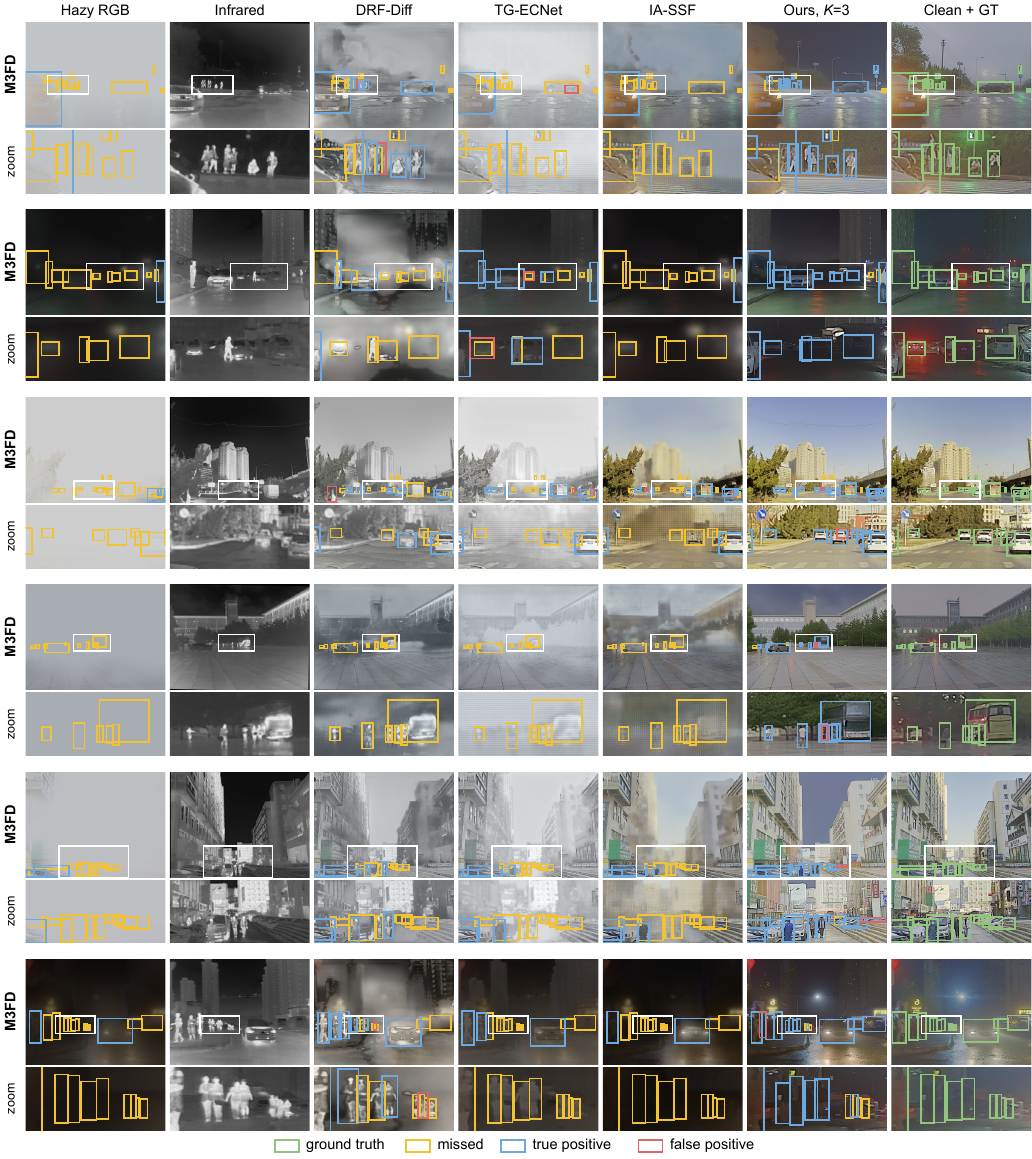}
\caption{\textbf{More qualitative results on M3FD.} Each row shows the three strongest competing methods of the dataset's table in the paper. Columns: hazy input, the infrared reference, DRF-Diff, TG-ECNet, IA-SSF, ours ($K{=}3$) and the clean frame with ground truth. Below each row, the region in the white rectangle is enlarged. Our fused detections are drawn on one of our restorations.}
\label{fig:qual_supp_m3fd}
\end{figure*}

\begin{figure*}[t]
\centering
\includegraphics[width=\textwidth]{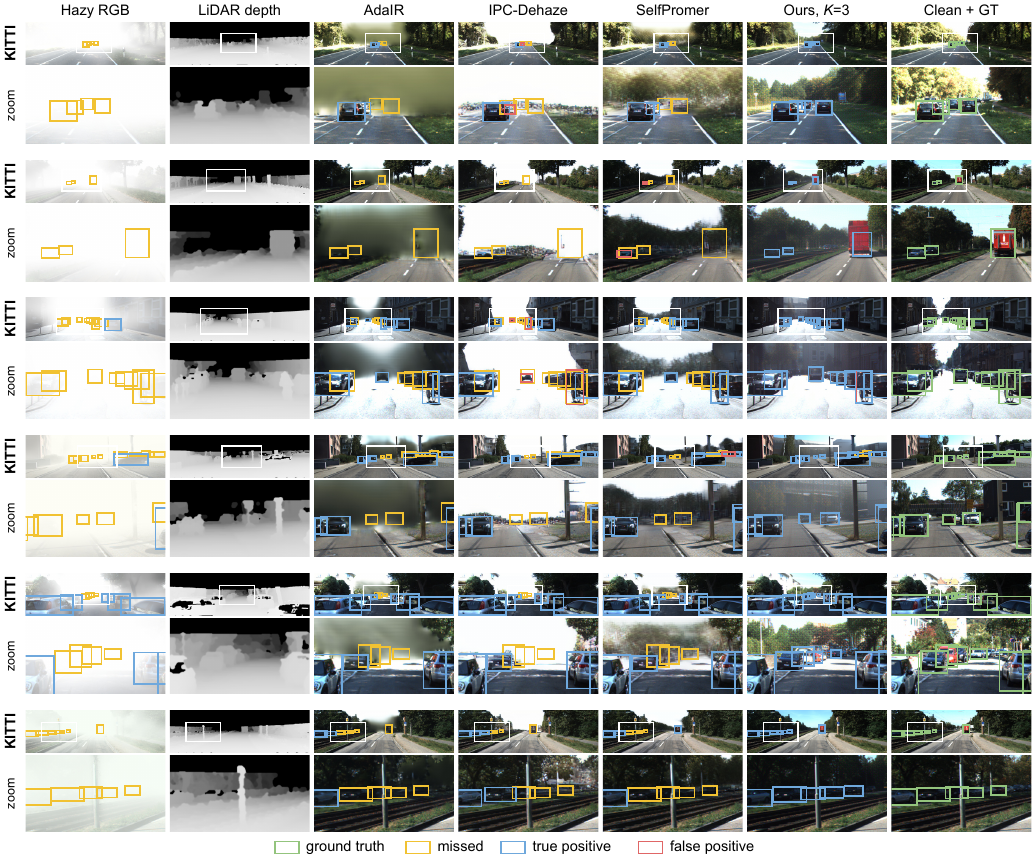}
\caption{\textbf{More qualitative results on KITTI.} Each row shows the three strongest competing methods of the dataset's table in the paper. Columns: hazy input, the LiDAR depth reference (pixels without a LiDAR return shown in black), AdaIR, IPC-Dehaze, SelfPromer, ours ($K{=}3$) and the clean frame with ground truth. Below each row, the region in the white rectangle is enlarged. Our fused detections are drawn on one of our restorations.}
\label{fig:qual_supp_kitti}
\end{figure*}

\begin{figure*}[t]
\centering
\includegraphics[width=\textwidth,height=0.88\textheight,keepaspectratio]{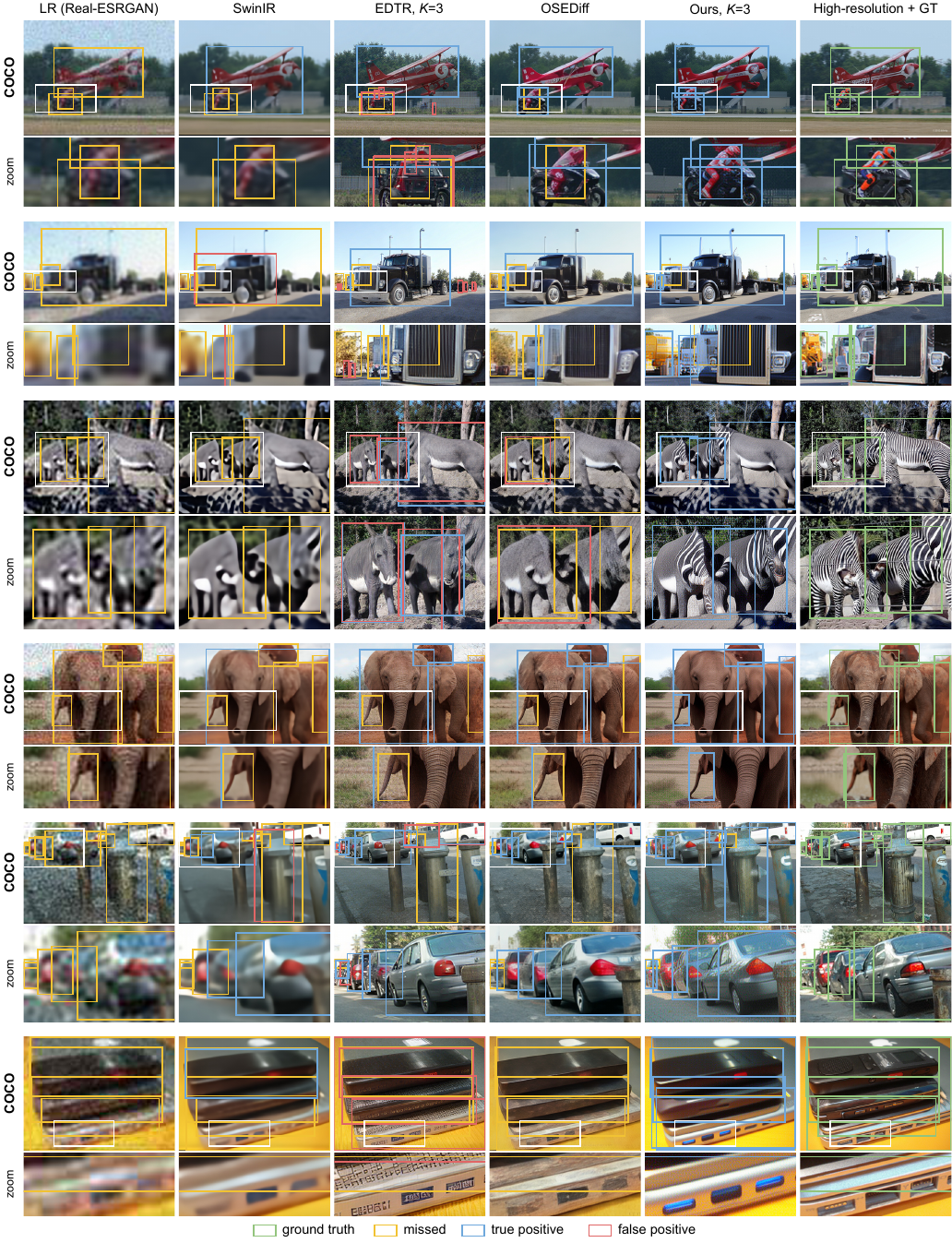}
\caption{\textbf{More qualitative results on COCO super-resolution (Real-ESRGAN degradation).} Each row shows the three strongest competing methods of the dataset's table in the paper. Columns: low-resolution input, SwinIR~\mbox{\cite{liang2021swinir}}, EDTR ($K{=}3$), OSEDiff~\mbox{\cite{wu2024osediff}}, ours ($K{=}3$) and the high-resolution frame with ground truth. Below each row, the region in the white rectangle is enlarged. Our fused detections are drawn on one of our restorations.}
\label{fig:qual_supp_coco}
\end{figure*}

\begin{figure*}[t]
\centering
\includegraphics[width=\textwidth,height=0.88\textheight,keepaspectratio]{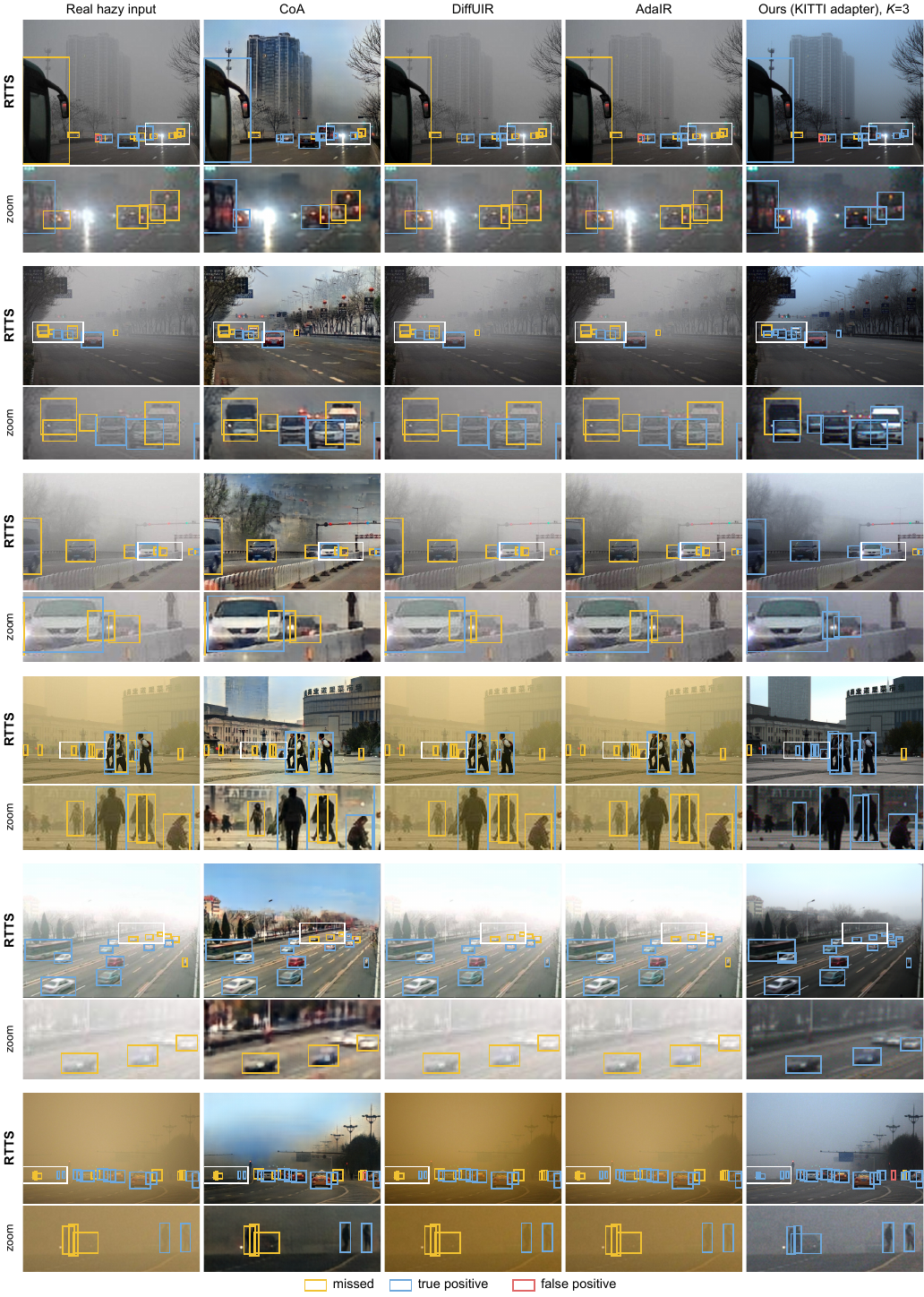}
\caption{\textbf{More qualitative results on real haze (RTTS).} Each row shows the three strongest competing methods of the dataset's table in the paper. Columns: hazy input, CoA, DiffUIR, AdaIR and ours (the KITTI depth adapter, $K{=}3$). RTTS has no clean frames. Below each row, the region in the white rectangle is enlarged. Our fused detections are drawn on one of our restorations.}
\label{fig:qual_supp_rtts}
\end{figure*}

\Cref{fig:qual_supp_m3fd,fig:qual_supp_kitti,fig:qual_supp_coco,fig:qual_supp_rtts} extend the qualitative comparison of~\cref{fig:qual} of the paper. As there, our restorations remove more of the haze and recover sharper details, so the detector finds more of the objects. Fusing the detections also raises the confidence of real objects while demoting hallucinations.

%% file: tab/supp_times.tex
\begin{table}[!ht]
\centering
\footnotesize
\setlength{\tabcolsep}{3pt}
\begin{tabular}{@{}l rr rr@{}}
\toprule
& \multicolumn{2}{c}{Whole run} & \multicolumn{2}{c}{To chosen ckpt.} \\
\cmidrule(lr){2-3} \cmidrule(l){4-5}
Method & L40S-h & $\times$ ours & L40S-h & $\times$ ours \\
\midrule
\multicolumn{5}{@{}l}{\textit{M3FD}} \\
\textbf{Ours-IR (RGB + IR), step 500} & 29.2 & -- & 9.7 & -- \\
Ours-RGB, step 500 of 2,500 & 20.2 & -- & 4.0 & -- \\
ReCoFuse~\cite{zhang2026recofuse} (fused, vis.) & 37.8 & 1.30 & 37.8 & 3.92 \\
DRF-Diff~\cite{drfdiff2026} & 46.7 & 1.60 & 32.9 & 3.41 \\
TG-ECNet~\cite{tgecnet2025} & 24.5 & 0.84 & 24.5 & 2.54 \\
IA-SSF~\cite{li2026iassf} & 29.5 & 1.01 & 26.6 & 2.75 \\
\midrule
\multicolumn{5}{@{}l}{\textit{KITTI}} \\
\textbf{Ours-D (RGB + depth), step 1,000} & 34.7 & -- & 11.6 & -- \\
Ours-RGB, step 3,000 & 23.4 & -- & 23.4 & -- \\
CoA~\cite{ma2025coa} & 37.5 & 1.08 & 22.9 & 1.98 \\
MB-TaylorFormer~\cite{qiu2023mbtaylorformer} & 29.2 & 0.84 & 23.4 & 2.01 \\
AdaIR~\cite{cui2025adair} & 33.2 & 0.96 & 33.2 & 2.86 \\
IPC-Dehaze~\cite{fu2025ipcdehaze} & 41.5 & 1.20 & 36.9 & 3.18 \\
DiffUIR~\cite{zheng2024diffuir} & 30.8 & 0.89 & 17.0 & 1.46 \\
SelfPromer~\cite{wang2024selfpromer} & 86.3 & 2.49 & 86.3 & 7.44 \\
\midrule
\multicolumn{5}{@{}l}{\textit{COCO}} \\
\textbf{Ours, Real-ESRGAN, step 4,000} & 17.1 & -- & 15.2 & -- \\
\textbf{Ours, $\times$8, step 6,500} & 34.2 & -- & 34.2 & -- \\
EDTR~\cite{kim2025edtr}, Real-ESRGAN & 29.2 & 1.71 & 29.2 & 1.92 \\
EDTR, $\times$8 & 35.3 & 1.03 & 35.3 & 1.03 \\
\bottomrule
\end{tabular}
\caption{\textbf{Training time of our adapters and of the competing methods we train.} L40S GPU-hours for the whole run and up to the checkpoint each table prints, our adapters first within each dataset. $\times$ ours divides by our adapter of the same dataset: Ours-IR on M3FD, Ours-D on KITTI, and the matching super-resolution adapter on COCO (bold).}
\label{tab:supp_times}
\end{table}

%% file: tab/supp_released_vs_trained.tex
\begin{table}[!ht]
\centering
\small
\setlength{\tabcolsep}{4pt}
\resizebox{\ifdim\width>\columnwidth\columnwidth\else\width\fi}{!}{\begin{tabular}{l cc c cc}
\toprule
 & \multicolumn{2}{c}{RGB det. (YOLO26x)} & & \multicolumn{2}{c}{Fusion det. (ICAFusion)} \\
\cmidrule(lr){2-3} \cmidrule(lr){5-6}
Method & rel. & ret. & & rel. & ret. \\
\midrule
\multicolumn{6}{l}{\textit{M3FD, 500 test frames}} \\
ReCoFuse~\cite{zhang2026recofuse} (fused) & .170 & \textbf{.193} & & .363 & \textbf{.416} \\
ReCoFuse (vis.) & .111 & \textbf{.171} & & .367 & \textbf{.416} \\
DRF-Diff~\cite{drfdiff2026} & .105 & \textbf{.203} & & .368 & \textbf{.411} \\
TG-ECNet~\cite{tgecnet2025} & .174 & \textbf{.256} & & .382 & \textbf{.433} \\
IA-SSF~\cite{li2026iassf} & .121 & \textbf{.276} & & .387 & \textbf{.455} \\
\midrule
\multicolumn{6}{l}{\textit{KITTI, 1,291 test frames}} \\
CoA~\cite{ma2025coa} & .231 & \textbf{.345} & & .412 & \textbf{.431} \\
MB-TaylorFormer~\cite{qiu2023mbtaylorformer} & .177 & \textbf{.344} & & .407 & \textbf{.451} \\
AdaIR~\cite{cui2025adair} & .177 & \textbf{.369} & & .404 & \textbf{.460} \\
IPC-Dehaze~\cite{fu2025ipcdehaze} & .320 & \textbf{.387} & & .431 & \textbf{.453} \\
DiffUIR~\cite{zheng2024diffuir} & .183 & \textbf{.281} & & .406 & \textbf{.443} \\
\bottomrule
\end{tabular}}
\caption{\textbf{Released and retrained versions of the competing methods.} mAP$_{50\text{-}95}$ on the test frames of~\cref{tab:main_m3fd,tab:main_kitti} of the paper. rel.: the authors' released weights. ret.: our retraining, the version in the paper. Bold: the better of the two versions.}
\label{tab:supp_released_vs_trained}
\end{table}

%% file: tab/supp_m3fd_dist.tex
\begin{table*}[t]
\centering
\small
\setlength{\tabcolsep}{3pt}
\resizebox{\ifdim\width>\textwidth\textwidth\else\width\fi}{!}{\begin{tabular}{l c c c@{\hspace{8pt}}c@{\hspace{8pt}}ccc@{\hspace{8pt}}c@{\hspace{8pt}}ccc}
\toprule
 & & Box & Train & \multicolumn{4}{c}{RGB det. (YOLO26x)} & \multicolumn{4}{c}{RGB + IR det. (ICAFusion)} \\
\cmidrule(lr){5-8} \cmidrule(lr){9-12}
Method & $K$ & labels & frames & All & $<$20\,m & 20--40\,m & $\geq$40\,m & All & $<$20\,m & 20--40\,m & $\geq$40\,m \\
\textit{GT boxes} & & & & \textit{4,130} & \textit{1,116} & \textit{1,377} & \textit{1,637} & \textit{4,130} & \textit{1,116} & \textit{1,377} & \textit{1,637} \\
\midrule
Clean images & -- & -- & -- & .602 & .701 & .632 & .503 & .643 & .732 & .675 & .551 \\
Hazy input & -- & no & -- & .107 & .381 & .044 & .006 & .371 & .601 & .392 & .230 \\
\midrule
Label-tuned & -- & yes & 3,292 & .303 & .549 & .431 & .069 & \underline{.541} & .694 & .611 & \textbf{.400} \\
\midrule
DCP~\cite{he2011dcp} & -- & no & -- & .201 & .505 & .226 & .020 & .436 & .683 & .492 & .254 \\
ReCoFuse~\cite{zhang2026recofuse} (fused) & -- & no & 3,292 & .193 & .498 & .184 & .023 & .416 & .638 & .495 & .221 \\
ReCoFuse (vis.) & -- & no & 3,292 & .171 & .498 & .141 & .011 & .416 & .675 & .474 & .221 \\
DRF-Diff~\cite{drfdiff2026} & -- & no & 3,292 & .203 & .457 & .240 & .056 & .411 & .633 & .473 & .247 \\
TG-ECNet~\cite{tgecnet2025} & -- & no & 3,292 & .256 & .591 & .292 & .035 & .433 & .668 & .508 & .238 \\
IA-SSF~\cite{li2026iassf} & -- & no & 3,292 & .276 & .569 & .359 & .047 & .455 & .697 & .549 & .245 \\
\midrule
Ours-RGB & 1 & no & 3,292 & .288 & .636 & .367 & .028 & .457 & .708 & .546 & .250 \\
Ours-RGB & 3 & no & 3,292 & .305 & .645 & .404 & .039 & .475 & .714 & .571 & .271 \\
Ours-RGB & 5 & no & 3,292 & .311 & .643 & .417 & .041 & .479 & .711 & .575 & .276 \\
Ours-IR & 1 & no & 3,292 & .429 & .674 & .530 & .210 & .516 & .710 & .617 & .331 \\
Ours-IR & 3 & no & 3,292 & \underline{.470} & \textbf{.687} & \underline{.571} & \underline{.261} & .540 & \underline{.721} & \underline{.640} & .364 \\
Ours-IR & 5 & no & 3,292 & \textbf{.479} & \underline{.685} & \textbf{.582} & \textbf{.272} & \textbf{.546} & \textbf{.724} & \textbf{.641} & \underline{.376} \\
\bottomrule
\end{tabular}}
\caption{\textbf{Results by object distance (M3FD, YOLO26x).} \Cref{tab:main_m3fd} of the paper by object distance instead of object size. mAP$_{50\text{-}95}$ on the 500 test frames.}
\label{tab:supp_m3fd_dist}
\end{table*}

%% file: tab/supp_kitti_dist.tex
\begin{table*}[t]
\centering
\small
\setlength{\tabcolsep}{3pt}
\resizebox{\ifdim\width>\textwidth\textwidth\else\width\fi}{!}{\begin{tabular}{l c c c@{\hspace{8pt}}c@{\hspace{8pt}}ccc@{\hspace{8pt}}c@{\hspace{8pt}}ccc}
\toprule
 & & Box & Train & \multicolumn{4}{c}{RGB det. (YOLO26x)} & \multicolumn{4}{c}{RGB + depth det. (ICAFusion)} \\
\cmidrule(lr){5-8} \cmidrule(lr){9-12}
Method & $K$ & labels & frames & All & $<$20\,m & 20--40\,m & $\geq$40\,m & All & $<$20\,m & 20--40\,m & $\geq$40\,m \\
\textit{GT boxes} & & & & \textit{7,041} & \textit{3,614} & \textit{2,400} & \textit{1,027} & \textit{7,041} & \textit{3,614} & \textit{2,400} & \textit{1,027} \\
\midrule
Clean images & -- & -- & -- & .524 & .533 & .512 & .334 & .506 & .450 & .518 & .339 \\
Hazy input & -- & no & -- & .125 & .253 & .016 & .004 & .396 & .404 & .354 & .205 \\
\midrule
Label-tuned & -- & yes & 5,000 & .364 & .486 & .309 & .089 & .433 & .429 & .409 & .209 \\
\midrule
\multicolumn{12}{l}{\textit{Dehazers}} \\
DCP~\cite{he2011dcp} & -- & no & -- & .245 & .420 & .128 & .035 & .439 & \textbf{.457} & .420 & .223 \\
CoA~\cite{ma2025coa} & -- & no & 5,000 & .345 & .481 & .265 & .072 & .431 & .433 & .413 & .187 \\
MB-TaylorFormer~\cite{qiu2023mbtaylorformer} & -- & no & 5,000 & .344 & .475 & .270 & .066 & .451 & .435 & .447 & .226 \\
AdaIR~\cite{cui2025adair} & -- & no & 5,000 & .369 & .490 & .307 & .081 & .460 & .446 & .458 & .231 \\
IPC-Dehaze~\cite{fu2025ipcdehaze} & -- & no & 5,000 & .387 & \textbf{.511} & .322 & .098 & .453 & \underline{.454} & .450 & .215 \\
DiffUIR~\cite{zheng2024diffuir} & -- & no & 5,000 & .281 & .430 & .183 & .046 & .443 & .435 & .435 & .229 \\
\midrule
\multicolumn{12}{l}{\textit{Depth-based}} \\
SelfPromer~\cite{wang2024selfpromer} & -- & no & 5,000 & .391 & .488 & .345 & .093 & .460 & .439 & .462 & .220 \\
\midrule
Ours-RGB & 1 & no & 5,000 & .396 & .499 & .355 & .098 & .448 & .440 & .449 & .196 \\
Ours-RGB & 3 & no & 5,000 & .421 & .499 & .393 & .134 & .467 & .432 & .483 & .230 \\
Ours-RGB & 5 & no & 5,000 & .428 & .503 & .403 & .142 & .473 & .432 & .491 & .240 \\
Ours-D & 1 & no & 5,000 & .425 & .503 & .389 & .144 & .462 & .440 & .465 & .229 \\
Ours-D & 3 & no & 5,000 & \underline{.454} & \underline{.504} & \underline{.432} & \textbf{.184} & \underline{.483} & .432 & \underline{.500} & \underline{.263} \\
Ours-D & 5 & no & 5,000 & \textbf{.459} & .503 & \textbf{.441} & \underline{.183} & \textbf{.486} & .430 & \textbf{.505} & \textbf{.271} \\
\bottomrule
\end{tabular}}
\caption{\textbf{Results by object distance (KITTI, YOLO26x).} \Cref{tab:main_kitti} of the paper by object distance instead of object size. mAP$_{50\text{-}95}$ on 1,291 test frames.}
\label{tab:supp_kitti_dist}
\end{table*}

%% file: tab/supp_rtts_all.tex
\resizebox{\linewidth}{!}{\begin{tabular}{l c cc c cc c cc c cc c cc c cc}
\toprule
 & & \multicolumn{2}{c}{YOLOv3 (VOC)} &  & \multicolumn{2}{c}{YOLO26x} &  & \multicolumn{2}{c}{Faster R-CNN R50} &  & \multicolumn{2}{c}{RetinaNet R50} &  & \multicolumn{2}{c}{YOLOX-s} &  & \multicolumn{2}{c}{YOLOv8n} \\
\cmidrule(lr){3-4} \cmidrule(lr){6-7} \cmidrule(lr){9-10} \cmidrule(lr){12-13} \cmidrule(lr){15-16} \cmidrule(lr){18-19}
Method & $K$ & mAP$_{50}$ & mAP$_{50\text{-}95}$ &  & mAP$_{50}$ & mAP$_{50\text{-}95}$ &  & mAP$_{50}$ & mAP$_{50\text{-}95}$ &  & mAP$_{50}$ & mAP$_{50\text{-}95}$ &  & mAP$_{50}$ & mAP$_{50\text{-}95}$ &  & mAP$_{50}$ & mAP$_{50\text{-}95}$ \\
\midrule
Hazy input & -- & .359 & .195 &  & .641 & .386 &  & .609 & .343 &  & .556 & .313 &  & .597 & .339 &  & .474 & .282 \\
\midrule
DCP~\cite{he2011dcp} & -- & .373 & .203 &  & .634 & .386 &  & .607 & .345 &  & .559 & .317 &  & .591 & .336 &  & .489 & .294 \\
CoA~\cite{ma2025coa} & -- & .404 & .217 &  & .641 & .390 &  & .624 & .358 &  & .587 & .331 &  & .608 & .345 &  & .529 & .314 \\
MB-TaylorFormer~\cite{qiu2023mbtaylorformer} & -- & .374 & .204 &  & .640 & .387 &  & .613 & .347 &  & .570 & .320 &  & .599 & .339 &  & .487 & .290 \\
AdaIR~\cite{cui2025adair} & -- & .376 & .205 &  & .642 & .387 &  & .613 & .346 &  & .566 & .317 &  & .599 & .340 &  & .490 & .292 \\
IPC-Dehaze~\cite{fu2025ipcdehaze} & -- & .413 & .220 &  & .638 & .387 &  & .629 & .356 &  & .596 & .332 &  & .610 & .345 &  & .535 & .316 \\
DiffUIR~\cite{zheng2024diffuir} & -- & .373 & .203 &  & .641 & .387 &  & .614 & .347 &  & .567 & .318 &  & .601 & .341 &  & .486 & .290 \\
SelfPromer~\cite{wang2024selfpromer} & -- & .336 & .179 &  & .601 & .367 &  & .558 & .316 &  & .501 & .283 &  & .548 & .311 &  & .446 & .266 \\
\midrule
Ours-RGB & 1 & .407 & .219 &  & .646 & \underline{.391} &  & .631 & .359 &  & .599 & .336 &  & .614 & \underline{.347} &  & .528 & .313 \\
Ours-RGB & 3 & .412 & .222 &  & \underline{.663} & \underline{.391} &  & \underline{.641} & \underline{.365} &  & .606 & .340 &  & .617 & .341 &  & \underline{.545} & .308 \\
Ours-D & 1 & \underline{.417} & \underline{.223} &  & .646 & \underline{.391} &  & .638 & .363 &  & \underline{.610} & \underline{.343} &  & \underline{.618} & \textbf{.350} &  & .540 & \textbf{.320} \\
Ours-D & 3 & \textbf{.427} & \textbf{.229} &  & \textbf{.667} & \textbf{.393} &  & \textbf{.653} & \textbf{.371} &  & \textbf{.624} & \textbf{.350} &  & \textbf{.626} & \underline{.347} &  & \textbf{.562} & \underline{.318} \\
\bottomrule
\end{tabular}}